\documentclass[10pt,twocolumn,letterpaper]{article}

\usepackage[pagenumbers]{cvpr}

\usepackage[T1]{fontenc}
\usepackage{placeins}
\patchcmd{\abstract}{\vspace*{12pt}}{\vspace*{4pt}}{}{}
\patchcmd{\endabstract}{\vspace*{12pt}}{\vspace*{0pt}}{}{}

\usepackage{needspace}  
\usepackage{colortbl}
\definecolor{resulttint}{RGB}{235,246,243}

\makeatletter
\renewcommand{\paragraph}{\@startsection{paragraph}{4}{\z@}{6pt}{-0.5em}{\normalfont\normalsize\bfseries}}
\makeatother

\usepackage{pifont}  
\newcommand{\ours}{\textup{GeoTENET}\xspace}  

\usepackage{tcolorbox}
\tcbuselibrary{skins}
\definecolor{promptplan}{HTML}{1F65B7}
\definecolor{promptexec}{HTML}{6235A3}
\definecolor{promptrev}{HTML}{1B6E22}
\newtcolorbox{promptbox}[2]{enhanced,colback=black!4,colframe=#1,colbacktitle=#1,coltitle=white,
 boxrule=.8pt,arc=3pt,left=9pt,right=9pt,top=5pt,bottom=5pt,toptitle=4pt,bottomtitle=4pt,
 fonttitle=\bfseries\normalsize,fontupper=\small,title={#2},before skip=0pt,after skip=6pt}
\newcommand{\ph}[1]{\{#1\}}                                                   
\newcommand{\psec}[1]{\par\vspace{4pt}\noindent[#1]\par\nobreak}                   
\newcounter{pnum}
\newenvironment{nlist}{\begin{list}{\arabic{pnum}.}{\usecounter{pnum}\setlength{\leftmargin}{1.2em}%
 \setlength{\labelwidth}{.9em}\setlength{\labelsep}{.3em}\setlength{\itemsep}{0pt}\setlength{\parsep}{0pt}%
 \setlength{\topsep}{1pt}\setlength{\partopsep}{0pt}}}{\end{list}}

\definecolor{cvprblue}{rgb}{0.21,0.49,0.74}
\usepackage[pagebackref,breaklinks,colorlinks,allcolors=cvprblue]{hyperref}
\hypersetup{pdftitle={GeoTENET: When Plans Meet Evidence in Geospatial Agentic Reasoning},pdfauthor={Mohamed Atef Abouelhadid, Muhammad Akhtar Munir, Fahad Shahbaz Khan, Salman Khan}}
\usepackage[rightcaption]{sidecap}
\sidecaptionvpos{table}{t}
\usepackage{caption} 

\def\confName{CVPR}
\def\confYear{2027}

\title{GeoTENET: When Plans Meet Evidence in Geospatial Agentic Reasoning}

\author{
Mohamed Atef Abouelhadid\textsuperscript{1}\enspace
Muhammad Akhtar Munir\textsuperscript{1}\enspace
Fahad Shahbaz Khan\textsuperscript{1,2}\enspace
Salman Khan\textsuperscript{1,3,\,*}\\[4pt]
{\normalsize\textsuperscript{1}Mohamed bin Zayed University of Artificial Intelligence, United Arab Emirates}\\
{\normalsize\textsuperscript{2}Link\"oping University, Sweden\qquad
\textsuperscript{3}Australian National University, Australia}\\
{\normalsize\textsuperscript{*}Corresponding author}
}

\makeatletter
\g@addto@macro\@maketitle{
\begin{center}
\begin{minipage}{\textwidth}
\centering
\captionsetup{type=figure}
\includegraphics[width=0.85\linewidth]{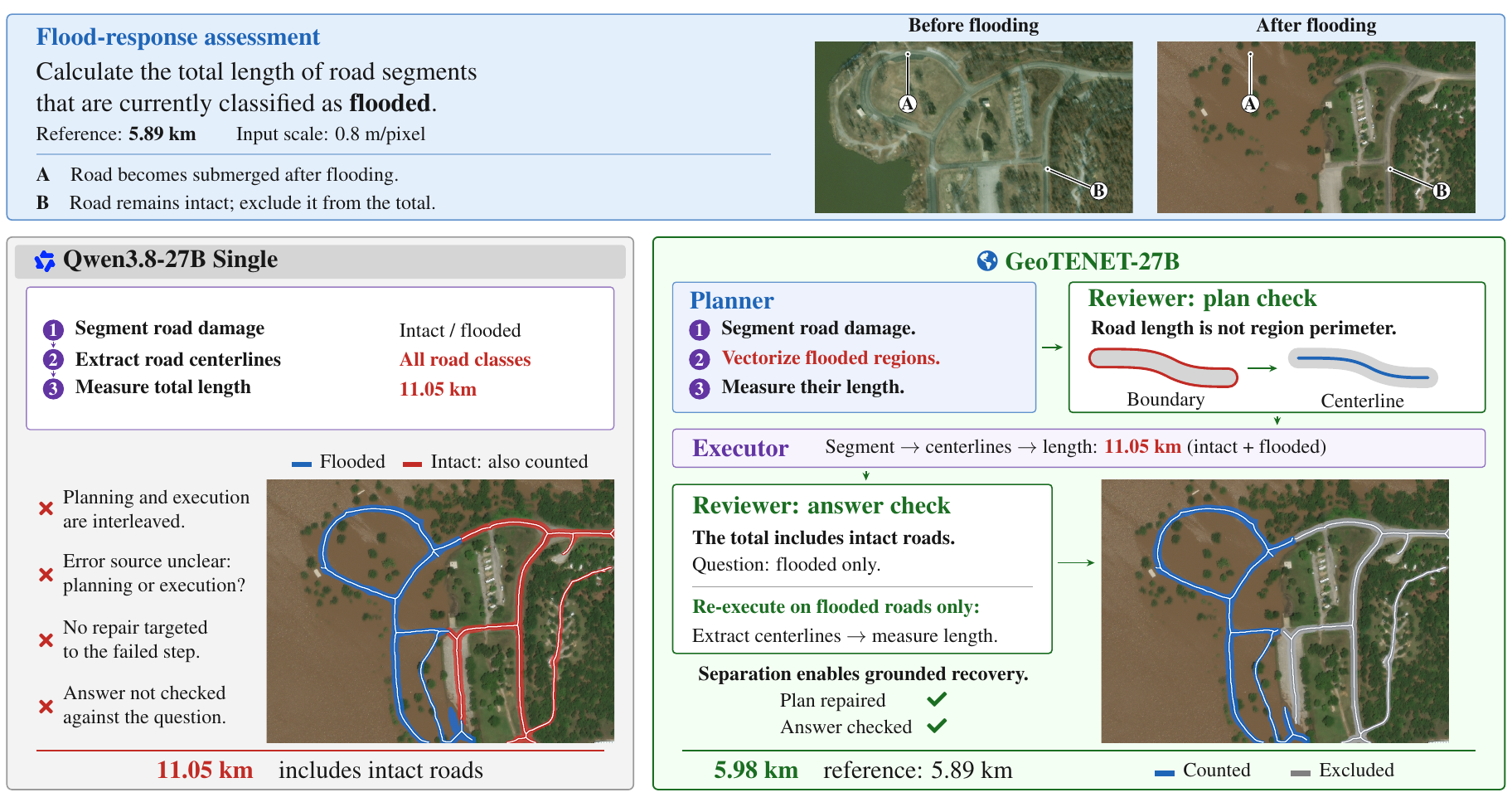}\vspace{-1em}
\caption{\textbf{Separating planning and execution enables grounded recovery.} The single agent falsely includes intact roads (11.05\,km). \ours reviews the plan to use road centerlines and the answer to exclude intact roads (5.98\,km; reference: 5.89\,km).}
\label{fig:teaser}
\end{minipage}
\end{center}
}
\makeatother

\begin{document}
\flushbottom 
\maketitle

\begin{abstract}
Geospatial agents can execute valid tool calls yet answer the wrong question. 
Correcting these failures requires distinguishing errors in the intended workflow from errors in its execution. 
We introduce GeoTENET, a plan-execute-review framework that makes this distinction explicit. 
A planner specifies operations and their dependencies, while an executor grounds tool arguments in observations as they become available. 
A frozen reviewer compares the plan, selected tool results, and final answer against the question and visual evidence, directing re-execution for action-level errors or replanning for workflow-level failures. 
We train both roles on 14,538 paired examples reconstructed from OpenEarthAgent trajectories, using step references to keep plans independent of execution-derived values.
We also upgrade OpenEarthAgent's perception tools to strengthen visual evidence.
Controlled ablations show that review improves answer accuracy by 7.10 points with updated tools, while upgrading the tools adds 10.85 points with all three roles fixed.
GeoTENET achieves the highest answer accuracy among compared agents on OpenEarthAgent, DORA, and Earth-Bench, transferring the same planner and executor adapters to both external benchmarks without further training.
Code, weights and project page: \url{https://github.com/mbzuai-oryx/GeoTENET}.
\end{abstract}

\section{Introduction}
\label{sec:intro}

Geospatial agents translate natural-language questions into visual, spatial, and numerical operations~\cite{shabbir2026openearthagent,feng2026earthagent}. However, successful tool execution does not guarantee a correct answer. When estimating the length of flooded roads, an agent may measure region boundaries instead of centerlines or include intact roads in the total. Oftentimes, each tool call can execute successfully while the workflow computes the wrong quantity. Correcting these failures requires distinguishing errors in the intended computation from errors in its execution, i.e., a missing operation requires replanning, whereas incorrect arguments under an appropriate plan require re-execution (see Fig.~\ref{fig:teaser}).

Existing methods provide complementary foundations for this distinction. ReAct~\cite{yao2023react} interleaves reasoning and tool use, while visual programming systems~\cite{gupta2023visprog,suris2023vipergpt,marsili2025vadar} express computations as executable programs. Plan-and-Act~\cite{erdogan2025planandact} learns separate planning and execution policies, and other approaches coordinate specialized agents and verify intermediate outputs~\cite{yu2026mact,hasan2026geodisaster}. More closely, Earth-Agent-Pro \cite{lv2026earthagentpro} supports execution-adaptive workflow repair, GeoContra \cite{xiao2026geocontra} verifies GIS programs against executable task specifications, and RSure-Agent \cite{liu2026rsure} assesses tool-observation reliability.
Building on these advances, we study how the question, explicit plan, and observed evidence can jointly guide correction across planning, execution, and final-answer generation. Grounding this process in observations is essential, since self-correction without external feedback can introduce new errors~\cite{huang2024selfcorrect}.

To this end, we introduce \textbf{GeoTENET}, a plan-execute-review framework that separates \emph{what should be computed} from \emph{what was done} (\cref{fig:teaser}). The \textit{planner} specifies operations and dependencies, while the \textit{executor} resolves observation-dependent arguments and executes tool calls. A frozen \textit{reviewer} checks the plan before execution, selected tool results, and the final answer, requesting action-level re-execution or workflow-level replanning within a fixed intervention budget. Explicit plans thus serve both to guide execution and to support review across stages, without predefined executable task specifications or reviewer training. Only the reviewer sees the images: the planner and executor learn from trajectories where vision comes only through tools, while the zero-shot reviewer checks the plan, tool outputs, and answer against the image directly.

To train the planner and executor, we reconstruct 14,538 paired examples from OpenEarthAgent \cite{shabbir2026openearthagent} trajectories. Planner targets replace execution-derived values with step references and express repeated per-object operations as \emph{for-each} instructions; executor histories retain the observed values needed to resolve arguments. The two roles use separate LoRA adapters~\cite{hu2022lora} on a shared frozen backbone, which also serves as the reviewer without either adapter. Since reasoning and review depend on evidence quality, we also upgrade perception tools in \cite{shabbir2026openearthagent} through query-based detector selection, building-level damage records, context-preserving region descriptions, and updated OCR.

GeoTENET improves answer accuracy over its zero-shot backbone by {6.08} points on OpenEarthAgent and {6.50} on DORA v1.1~\cite{wang2026dora}. It exceeds the strongest compared agents by {5.11} and {5.37} points, respectively, and the best published baseline in the Earth-Bench comparison~\cite{feng2026earthagent} by {5.27 points}. The same planner and executor adapters transfer to both external benchmarks without further training. Controlled ablations show that review adds {7.10} points to the trained planner-executor with updated tools, while perception upgrades add {10.85} points with all three agent roles fixed.

Our contributions are threefold:
\begin{itemize}
    \item A plan-execute-review framework with a frozen reviewer that checks plans, selected tool results, and final answers to direct evidence-grounded re-execution or replanning.
    \item Paired supervision reconstructed from 14,538 OpenEarthAgent trajectories, separating planned operations and dependencies from execution-derived values.
    \item Perception-tool upgrades and evaluation across three benchmarks, with transfer without further adapter training and controlled analyses of training, review, and evidence quality.
\end{itemize}

\section{Related Work}
\label{sec:related}

\noindent\textbf{Geospatial tool-use agents:}
Building on ReAct~\cite{yao2023react}, ThinkGeo~\cite{shabbir2025thinkgeo} evaluates agents on optical and SAR tasks, OpenEarthAgent~\cite{shabbir2026openearthagent} learns tool use from executable trajectories, and Earth-Agent~\cite{feng2026earthagent} provides tools for RGB, spectral, and remote-sensing product analysis.
A separate work, OpenEarth-Agent~\cite{zhao2026openearth}, creates new tools for unseen data, GeoEvolver~\cite{dai2026geoevolver} accumulates tool experience across tasks, and DORA~\cite{wang2026dora} separates tool selection, argument grounding, and workflow composition as sources of error.
Most of these agents interleave reasoning with tool calls without an explicit plan, so a wrong answer is hard to attribute to planning or to execution.
\textbf{Planning and recovery:}
VISPROG \cite{gupta2023visprog}, ViperGPT \cite{suris2023vipergpt}, and VADAR \cite{marsili2025vadar} express visual computations as executable programs, and AdaPlanner~\cite{sun2023adaplanner} and ADaPT~\cite{prasad2024adapt} revise plans after environmental feedback or failed subtasks.
Plan-and-Act~\cite{erdogan2025planandact} learns separate planning and execution policies, and its dynamic variant replans after every action.
Earth-Agent-Pro~\cite{lv2026earthagentpro} trains a skill-guided planner and executor, validates candidate workflows before execution, repairs the workflow suffix after failed calls, and reopens steps when evidence is incomplete.
These methods check tools and procedures or revise workflows during execution, but do not check the plan against the input imagery.
\textbf{Verification:}
GeoContra~\cite{xiao2026geocontra} checks GIS programs against executable task specifications, and RSure-Agent~\cite{liu2026rsure} verifies tool observations with deterministic checks, an image-based semantic verifier, and an offline-calibrated task-tool reliability prior.
Insight-V~\cite{dong2025insightv} and AgenTracer~\cite{zhang2026agentracer} train judges or failure-attribution models; CodeV~\cite{hou2025codev} trains with process rewards.
These approaches rely on supplied technical specifications, offline calibration, or dedicated training, whose coverage may not extend to new task families or tools.
\textbf{Perception tools for geospatial agents:}
Geospatial agents usually call one predefined model per tool for detection, change analysis, and region description~\cite{shabbir2026openearthagent,feng2026earthagent}, while specialized models such as LAE-DINO~\cite{pan2025laedino}, RSCoVLM~\cite{li2026rscovlm}, and TEOChat~\cite{irvin2025teochat} each target individual tasks.
A single fixed model per tool does not suit all scenes and queries, and its errors propagate to every dependent step.

\FloatBarrier

\begin{figure*}[t]
    \centering
    \includegraphics[width=0.85\textwidth]{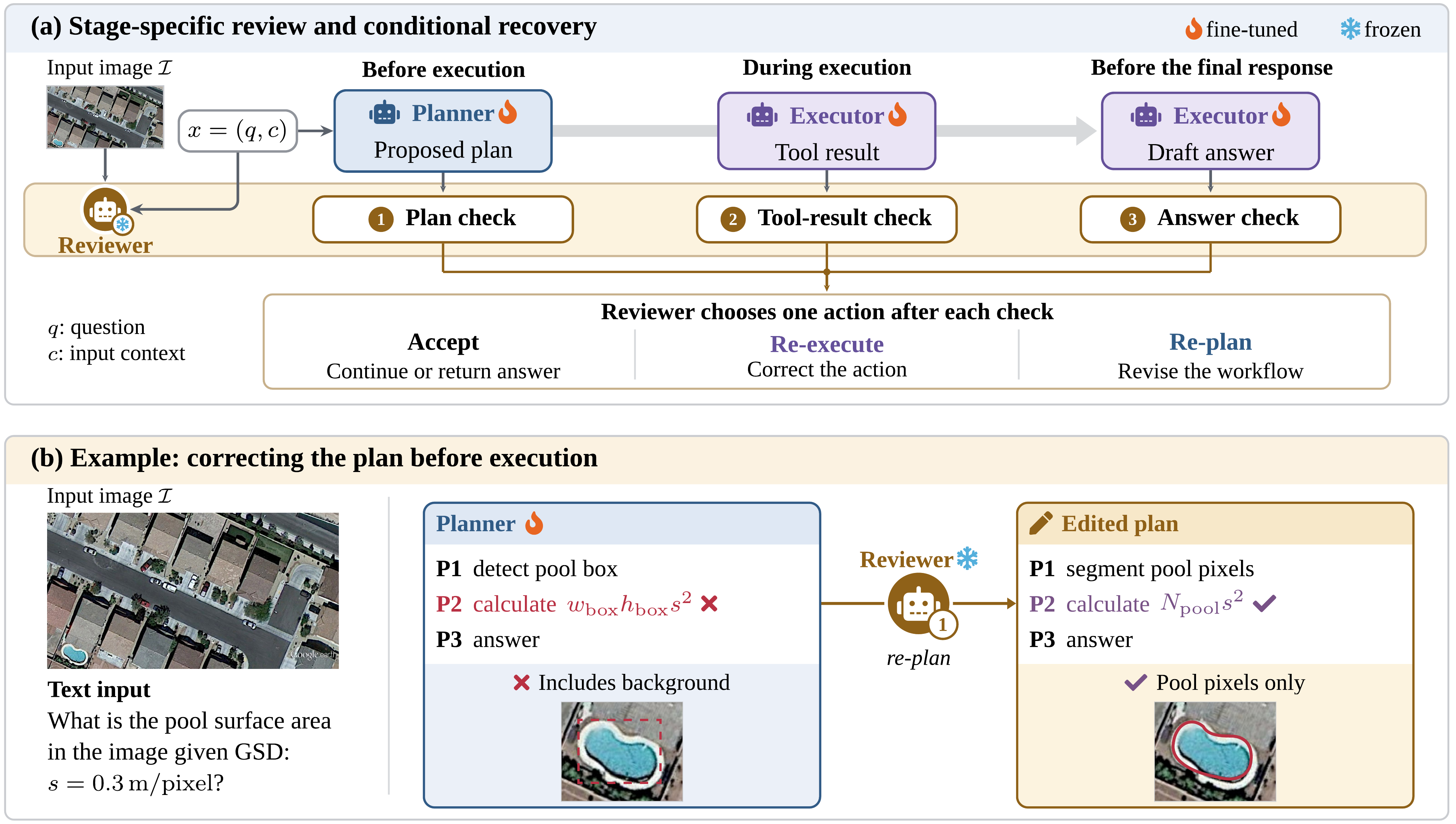}
    %
    \caption{\textbf{Overview of \ours.} \textbf{(a)} Agent interactions at three review stages. The frozen reviewer receives textual context and input images and selects an intervention permitted at the current stage. Replanning revises the workflow; re-execution returns to the executor. Tool-result review is invoked only when triggered. \textbf{(b)} A worked example of plan review: the reviewer identifies the use of bounding-box area, and a re-plan revises the workflow to compute segmented pool area. Region outlines are illustrative.}
    \label{fig:overview}
\end{figure*}

\section{Method}
\label{sec:method}

\subsection{Problem Formulation}
\label{sec:prelim}

A query $x=(q,c)$ contains a question $q$ and a description $c$ of the available inputs: a named location, optical or SAR imagery, a bi-temporal pair, or a georeferenced raster. 
The planner and executor receive this textual description and access the underlying data through tools $\mathcal T=\{T_1,\ldots,T_M\}$ for perception, geographic operations, and computation. 
At round $t$, action $a_t=(i_t,\alpha_t)$ invokes $T_{i_t}$ with arguments $\alpha_t$, returning $o_t=T_{i_t}(\alpha_t)$. Observations contain text, structured values, or artifact references. 
Let $e_t$ denote an executor response, from which the tool action $a_t$ is parsed at tool-calling turns. The ordered history is $h_t=((e_1,o_1),\ldots,(e_{t-1},o_{t-1}))$, and the answer $\hat y$ may contain text, an artifact, or both.

ReAct-style agents~\cite{yao2023react,shabbir2026openearthagent} interleave reasoning and actions within one policy. \ours also makes the intended workflow explicit, so the reviewer can compare it with the execution history (\cref{fig:overview}).

\subsection{Explicit Planning and Execution}
\label{sec:planexec}

\paragraph{Planner:}
Before tool use, the planner generates
\begin{equation}
P=\pi_{\mathrm{plan}}(x)=(s_1,\ldots,s_K),
\qquad s_k=(u_k,\rho_k),
\label{eq:plan}
\end{equation}
where $u_k$ is an instruction and $\rho_k\in\mathcal T\cup\{\mathrm{answer}\}$ names the intended tool or final-answer step. Instructions reference earlier outputs by step identifier instead of supplying unobserved values. Repeated operations use a single \emph{for-each} step over an earlier result. The plan thus specifies computations and dependencies while leaving observation-dependent arguments unresolved.

\paragraph{Executor:}
At a tool-calling round $t$, the executor conditions on the query, plan, and history:
\begin{equation}
a_t\sim\pi_{\mathrm{exec}}(\cdot\mid x,P,h_t).
\label{eq:exec}
\end{equation}
It identifies the active step, fills arguments from observed boxes, measurements, or artifact references, and issues one tool call. The observation enters $h_{t+1}$ before the next call. A loop may require several calls under the same step identifier. Once the required operations finish, the executor forms an answer from the recorded evidence.

\vspace{6pt}
\subsection{Evidence-Grounded Review}
\label{sec:reviewer}

The reviewer uses the shared frozen backbone without either trained adapter. 
Among the three reasoning roles, only the reviewer directly receives input images $\mathcal I$. 
It checks plans and answers at stage boundaries and intermediate tool results only when execution triggers review, aiming to limit unsupported revisions of valid steps~\cite{huang2024selfcorrect}.
Its inputs are $z_p=(x,P,\mathcal T,\mathcal I)$ for a plan, $z_t=(x,P,h_{t+1},\mathcal I)$ for a tool result, and $z_a=(x,P,h_{T+1},\hat y,\mathcal I)$ for the answer after $T$ calls. Allowed outcomes are
\begin{equation}
\begin{aligned}
R_{\mathrm{plan}}(z_p)&\in\{\text{accept},\text{re-plan}\},\\
R_{\mathrm{tool}}(z_t)&\in\{\text{accept},\text{re-execute},\text{re-plan}\},\\
R_{\mathrm{ans}}(z_a)&\in\{\text{accept},\text{re-execute},\text{re-plan}\}.
\end{aligned}
\label{eq:review}
\end{equation}
A re-execution request targets an incorrect or failed action under an appropriate plan. A replanning request targets a defect in the workflow, such as a missing operation, an unsuitable planned tool, or an unavailable dependency. The reviewer selects the intervention using the plan and available observations, subject to a fixed intervention budget (\cref{sec:supp_recovery}).
\par
\noindent\textbf{Plan check:}
The reviewer derives a candidate workflow from the question, input images, and tool descriptions, then compares its required computations with $P$. 
The comparison concerns required computations and dependencies rather than exact tool order. 
If the reviewer identifies an omitted requirement, a changed target or quantity, or an unsuitable tool, it requests a re-plan before execution.
\noindent\textbf{Tool-result review:}
Failed or empty responses, apparently redundant calls, and an approaching call limit can trigger review. These signals do not establish failure: an empty detection may be correct, and a loop may require repeated calls. The reviewer checks the active step, arguments, and observations, then accepts the result, requests re-execution with corrected arguments, or requests a re-plan of the remaining workflow.
\noindent\textbf{Answer check:} The reviewer compares $\hat y$ with the question, plan, and observations, checking completeness, numerical statements, arithmetic, and evidence support. It may request re-execution or replanning. A revised answer is returned only if a subsequent review accepts it.
\noindent\textbf{Review criteria:}
Related methods check process evidence~\cite{liu2026rsure} or spatial constraints~\cite{xiao2026geocontra}. Our checks cover target preservation, question coverage, tool suitability, and evidence support, rather than benchmark-specific failure cases. Review triggers and interventions remain fixed; tool descriptions provide task-specific information.

\subsection{Grounded Geospatial Evidence}
\label{sec:perception}

\ours retains the tool-call interface while changing how selected observations are produced.
For \texttt{TextToBbox}, a fine-tuned query-conditioned router inspects candidate boxes overlaid on the image and selects an output from GroundingDINO~\cite{liu2024groundingdino}, LAE-DINO~\cite{pan2025laedino}, Rex-Omni~\cite{jiang2026rexomni}, SAM3~\cite{carion2026sam3}, RSCoVLM~\cite{li2026rscovlm}, and ITC-OVAD~\cite{wei2024rtovad}, or an empty set. Router supervision uses labeled candidate outcomes, including verified no-object cases. Selected boxes also prompt SAM2 segmentation~\cite{ravi2025sam2}.

\texttt{ChangeDetection} produces building-level records. Localization from reproduced damage models~\cite{durnov2020xview2first,seferbekov2020xview2second}, boundary cues from a footprint model~\cite{dinov3hot2026}, and SAM3 masks~\cite{carion2026sam3} separate instances.
Damage predictions aggregated within each instance yield its box, area, class, and confidence. A vision-language model selects relevant records, and programmatic operations compute the requested counts and coordinates.
This reduces reliance on free-text arithmetic and value copying, although answers still depend on the predicted records and their selection.

Region-attribute descriptions use the marked scene, surroundings, and close-up. Single-image damage queries use class definitions; aligned image pairs can use the building table. HunyuanOCR-1.5~\cite{li2026hunyuanocr15} replaces EasyOCR~\cite{jaidedai2020easyocr}. These changes modify the observations available to the executor and reviewer.
See \cref{sec:supp_tools} for each pipeline's details.

\subsection{Training}
\label{sec:training}

The data in \cref{sec:data} provide planner pairs $(x,P)\in\mathcal D_P$ and executor trajectories $(x,P,\tau)\in\mathcal D_E$. We minimize
{\interdisplaylinepenalty=0 
\begin{align}
\mathcal L_P
  &=-\mathbb E_{\mathcal D_P}\sum_{j=1}^{L_P}\log p_{\theta_0,\phi_P}
  (P_j\mid x,P_{<j}),
  \label{eq:loss_plan}\\
\mathcal L_E
  &=-\mathbb E_{\mathcal D_E}\!\sum_{t=1}^{N}\sum_{j=1}^{L_t}\!\log p_{\theta_0,\phi_E}\!
  (e_{t,j}\mid x,\!P,\!h_t,e_{t,<j}).
  \label{eq:loss_exec}
\end{align}}
Here, $e_t$ identifies the active step and emits a tool call or final answer; the full response is the training target, with $a_t$ parsed from it at tool-calling turns. $L_P$ and $L_t$ count the output tokens in $P$ and $e_t$, and $N$ counts executor responses, including the final answer.

Only target response tokens contribute to the loss. Input prompts, tool observations, and the plan supplied to the executor are conditioning context and are masked from the loss. Each executor response uses only information available before that turn.




\paragraph{One backbone, three roles:}
Separate rank-32 LoRA adapters~\cite{hu2022lora}, $\phi_P$ and $\phi_E$, share the frozen Qwen3.8-27B~\cite{qwen2026qwen38} backbone $\theta_0$; $p_{\theta_0,\phi}$ denotes the model with adapter $\phi$ active. The reviewer uses $\theta_0$ with stage-specific prompts and no adapter training. Perception tools have their own models, and the router is trained separately.

\noindent\textbf{Single-agent counterpart:} We also LoRA-train a single agent on the same backbone and source trajectories, using the same tool implementations. It predicts tool calls and answers from $(x,h_t)$ without an explicit plan. The comparison keeps the backbone and source data fixed; the Planner-Executor system also uses reconstructed planning targets and a planning call. 

\noindent See \cref{sec:supp_training} for training configuration details.

\section{Experiments}
\label{sec:experiments}





\subsection{Datasets}
\label{sec:data}


\paragraph{Benchmarks:} \looseness=-1 OpenEarthAgent~\cite{shabbir2026openearthagent} provides 1,169 evaluated questions, including 145 requiring generated outputs. DORA v1.1~\cite{wang2026dora} contains 515 questions covering perception and assessment (T1), spatial relations (T2), operational planning (T3), temporal evolution (T4), and report synthesis (T5). 
Earth-Bench~\cite{feng2026earthagent} has 247 source records covering spectral imagery, remote-sensing products, and RGB imagery. We use Auto-Planning, which supplies no workflow. Trained only on OpenEarthAgent trajectories, the planner and executor transfer to DORA and Earth-Bench with their tool descriptions and no further adapter training.
\textbf{Planner and executor data:} We reconstruct OpenEarthAgent training trajectories~\cite{shabbir2026openearthagent} into 14,538 paired planner and executor examples.
GPT-5.6~\cite{openai2026gpt56} derives a global plan from each question and demonstrated trajectory. Planner inputs contain only the question and input metadata; targets replace execution-derived values with step references and consolidate per-object calls into \emph{for-each} instructions. Executor examples prepend the paired plan to cleaned action-observation conversations, label responses with active steps, and retain observed values in history. We repair input descriptions, dependencies, step-action alignment, and answer instructions, check pair consistency, and compact plans without losing executable steps. See \cref{sec:supp_data} for construction details.
\noindent\textbf{Router data:} Router training and validation use 19,220 and 1,772 image-query requests from optical detection, visual grounding, SAR detection, and OpenEarthAgent training trajectories~\cite{li2020dior,xia2018dota,zhan2023rsvg,li2024sardet}. 
Detector outputs and an empty-set candidate are scored against source annotations or recorded tool observations. 
Training includes single-object, paraphrased, and annotation-verified absent-class queries. 
Evaluation uses 2,452 requests over 2,313 images from ten datasets, excluded from router training and checked for overlap with all three benchmark test sets. See \cref{sec:supp_training_router} for router training details.
\textbf{Change-detection data:} We construct 1,000 questions from 500 xBD~\cite{gupta2019xbd} pairs held out from damage-model training, balancing disasters, damage levels, and building counts. 
Questions combine OpenEarthAgent training phrasings with additional templates and, like its training questions, ask for building counts, boxes, and locations, with references from xBD annotations. 
Exact-image and perceptual-hash checks with visual inspection remove detected overlap with all three benchmark test sets.
\textbf{Attribute data:} We evaluate color, heading, and damage class, the attributes asked about in the OpenEarthAgent training data. Color and heading queries come from OpenEarthAgent training tool calls, one per image, excluding development images, OpenEarthAgent test-image matches, and invalid boxes.
Two independent LLM passes label them without seeing tool responses; an LLM adjudicates disagreements, and unjudgeable cases are dropped, leaving 145 color and 143 heading queries.
Damage evaluation uses post-event images and labels of 200 buildings, 50 per severity class, from the same checked held-out xBD pairs. 

\begin{table*}[t]
\centering
\small
\setlength{\tabcolsep}{3.5pt}
\renewcommand{\arraystretch}{1.04}
\newcommand{\oease}[1]{{\fontsize{6.4}{7.7}\selectfont$\pm$\,#1}}
\caption{\textbf{OpenEarthAgent results.} Answer accuracy and trajectory metrics (\%, higher is better); \emph{Eff}: reference\,/\,max(agent, reference) tool calls. Values are mean $\pm$ standard error. 
All agents use the same tools. Bold/underline: best/second best.}
\label{tab:main_results}
\vspace{2pt}
{\fontsize{7.9}{9.5}\selectfont
\newcommand{\oeatable}{%
\begin{tabular}{lccccccc}
\toprule
\textbf{Model} & \textit{Ans} & \textit{Gen} & \textit{T-Any} & \textit{T-Ord} & \textit{T-EM} & \textit{ParAcc} & \textit{Eff} \\
\midrule
\multicolumn{8}{l}{\textbf{Commercial}} \\
GPT-5.5                & \underline{77.11}\,\oease{1.79} & 86.21\,\oease{2.99} & 79.35\,\oease{1.31} & 74.14\,\oease{1.62} & 66.96\,\oease{2.02} & 58.52\,\oease{2.20} & \textbf{98.14}\,\oease{0.28} \\
Gemini-3.1-Pro-Preview & 76.29\,\oease{1.90} & 86.90\,\oease{2.85} & 83.83\,\oease{1.01} & 79.94\,\oease{1.29} & \underline{73.11}\,\oease{1.67} & 58.36\,\oease{1.94} & \underline{97.10}\,\oease{0.36} \\
Claude-Opus-4.8        & 77.05\,\oease{2.06} & 90.57\,\oease{2.94} & 83.80\,\oease{1.08} & 79.33\,\oease{1.42} & 70.27\,\oease{1.95} & \underline{60.34}\,\oease{2.22} & 96.89\,\oease{0.42} \\
GPT-5.2                & 71.96\,\oease{1.79} & 86.21\,\oease{2.90} & 83.91\,\oease{1.03} & 79.74\,\oease{1.31} & 69.84\,\oease{1.81} & 57.76\,\oease{1.94} & 92.72\,\oease{0.65} \\
\midrule
\multicolumn{8}{l}{\textbf{Open-source}} \\
Qwen3.8-27B            & 76.14\,\oease{1.87} & \underline{94.48}\,\oease{1.92} & \underline{89.55}\,\oease{0.72} & \underline{85.32}\,\oease{1.01} & 68.56\,\oease{1.96} & 56.96\,\oease{1.96} & 86.65\,\oease{0.90} \\
Qwen3-32B              & 49.90\,\oease{1.77} & 34.48\,\oease{4.78} & 72.50\,\oease{1.51} & 68.47\,\oease{1.66} & 51.54\,\oease{1.44} & 41.33\,\oease{1.22} & 92.93\,\oease{0.49} \\
Gemma-4-31B            & 73.14\,\oease{1.80} & 87.59\,\oease{2.92} & 82.51\,\oease{1.09} & 78.71\,\oease{1.38} & 69.40\,\oease{1.86} & 57.80\,\oease{1.92} & 94.10\,\oease{0.55} \\
GLM-4.7-Flash-30B          & 51.53\,\oease{2.15} & 45.52\,\oease{4.21} & 71.35\,\oease{1.66} & 69.31\,\oease{1.78} & 54.90\,\oease{2.29} & 44.92\,\oease{1.98} & 84.52\,\oease{0.90} \\
InternVL3.5-38B        & 54.04\,\oease{1.90} & 68.28\,\oease{3.69} & 75.54\,\oease{1.49} & 72.79\,\oease{1.63} & 47.12\,\oease{1.46} & 37.80\,\oease{1.17} & 86.94\,\oease{0.60} \\
InternVL3.5-14B        & 40.77\,\oease{1.78} & 55.86\,\oease{4.21} & 67.69\,\oease{1.40} & 64.84\,\oease{1.56} & 39.18\,\oease{1.95} & 32.43\,\oease{1.51} & 83.65\,\oease{0.74} \\
Qwen3.5-9B             & 57.48\,\oease{1.80} & 75.17\,\oease{3.44} & 75.36\,\oease{1.23} & 72.27\,\oease{1.44} & 53.81\,\oease{2.18} & 39.97\,\oease{1.73} & 87.91\,\oease{0.77} \\
\midrule
\multicolumn{8}{l}{\textbf{Ours}} \\
\rowcolor{resulttint}
\ours-27B& \textbf{82.22}\,\oease{1.65} & \textbf{95.86}\,\oease{1.73} & \textbf{90.62}\,\oease{0.67} & \textbf{87.59}\,\oease{0.87} & \textbf{78.07}\,\oease{1.44} & \textbf{64.47}\,\oease{2.03} & 87.11\,\oease{0.91} \\
\bottomrule
\end{tabular}
}
\newsavebox{\oeawidth}
\setlength{\tabcolsep}{0pt}
\sbox{\oeawidth}{\oeatable}
\setlength{\tabcolsep}{\dimexpr(0.8\linewidth-\wd\oeawidth)/16\relax}
\oeatable
}
\end{table*}

\begin{table*}[t]
\centering
\small
\renewcommand{\arraystretch}{1.06}
\newcommand{\doracell}[2]{\begin{tabular}[c]{@{}c@{}}#1\\[-2pt]{\fontsize{6.4}{7.7}\selectfont$\pm$\,#2}\end{tabular}}
\caption{\textbf{DORA v1.1 results.} Task accuracy and trajectory metrics (\%, higher is better); DORA: macro-average of T1--T5; \emph{Eff}: reference\,/\,max(agent, reference) tool calls. Mean $\pm$ standard error. Shared tools and T5 summarizer. Bold/underline: best/second best.}
\label{tab:dora_v11}
\vspace{2pt}
{\fontsize{7.9}{9.5}\selectfont
\setlength{\tabcolsep}{2pt}
\newcommand{\doratable}{%
\begin{tabular}{lccccccccccc}
\toprule
\textbf{Model} & \textit{DORA} & \textit{T1} & \textit{T2} & \textit{T3} & \textit{T4} & \textit{T5}
& \textit{T-Any} & \textit{T-Ord} & \textit{T-EM} & \textit{ParAcc} & \textit{Eff} \\
\midrule
Gold Trajectory & 80.80 & 76.35 & 68.28 & 82.68 & 90.32 & 86.35 & 100.00 & 100.00 & 100.00 & 100.00 & 100.00 \\
\midrule
\multicolumn{12}{l}{\textbf{Commercial}} \\
GPT-5.5 & \doracell{64.10}{3.20} & \doracell{\underline{59.26}}{5.41} & \doracell{58.83}{4.73} & \doracell{63.23}{4.80} & \doracell{\underline{69.24}}{9.90} & \doracell{69.91}{3.65} & \doracell{67.17}{2.04} & \doracell{60.61}{1.82} & \doracell{35.41}{2.06} & \doracell{41.46}{1.69} & \doracell{\textbf{97.04}}{0.63} \\
Claude Opus 4.8 & \doracell{\underline{64.69}}{2.79} & \doracell{58.46}{5.17} & \doracell{60.68}{4.00} & \doracell{\underline{66.23}}{4.54} & \doracell{67.78}{9.19} & \doracell{70.32}{3.59} & \doracell{71.27}{1.44} & \doracell{65.76}{1.27} & \doracell{38.56}{1.82} & \doracell{\underline{45.24}}{1.44} & \doracell{92.14}{1.46} \\
Gemini 3.1 Pro & \doracell{47.99}{2.40} & \doracell{46.64}{4.37} & \doracell{45.13}{4.38} & \doracell{52.32}{4.45} & \doracell{57.15}{7.56} & \doracell{38.71}{4.58} & \doracell{69.84}{1.68} & \doracell{64.31}{1.48} & \doracell{\underline{38.96}}{2.14} & \doracell{44.65}{1.80} & \doracell{\underline{94.70}}{1.35} \\
\midrule
\multicolumn{12}{l}{\textbf{Open-source}} \\
Qwen3.8-27B & \doracell{63.56}{2.86} & \doracell{57.96}{4.99} & \doracell{60.60}{4.47} & \doracell{64.23}{4.71} & \doracell{64.35}{9.17} & \doracell{\underline{70.69}}{3.36} & \doracell{\underline{74.70}}{1.26} & \doracell{\underline{67.45}}{1.21} & \doracell{36.57}{2.15} & \doracell{44.12}{1.57} & \doracell{90.58}{1.63} \\
Gemma-4-31B & \doracell{60.73}{3.54} & \doracell{58.10}{5.09} & \doracell{\underline{63.61}}{4.40} & \doracell{64.23}{4.82} & \doracell{61.62}{13.12} & \doracell{56.07}{4.39} & \doracell{70.23}{1.16} & \doracell{64.67}{1.12} & \doracell{37.11}{1.89} & \doracell{43.43}{1.72} & \doracell{93.10}{1.89} \\
GLM-4.7-Flash-30B & \doracell{43.27}{3.49} & \doracell{43.59}{5.00} & \doracell{44.64}{5.46} & \doracell{45.88}{7.27} & \doracell{35.18}{7.91} & \doracell{47.07}{5.08} & \doracell{63.67}{1.86} & \doracell{58.18}{1.70} & \doracell{31.46}{2.08} & \doracell{34.81}{1.97} & \doracell{81.47}{2.19} \\
\midrule
\multicolumn{12}{l}{\textbf{Ours}} \\
\rowcolor{resulttint}
\ours-27B & \doracell{\textbf{70.06}}{3.12} & \doracell{\textbf{67.48}}{5.21} & \doracell{\textbf{66.91}}{4.36} & \doracell{\textbf{69.73}}{4.60} & \doracell{\textbf{70.94}}{9.71} & \doracell{\textbf{75.22}}{4.16} & \doracell{\textbf{80.14}}{1.34} & \doracell{\textbf{73.20}}{1.36} & \doracell{\textbf{39.64}}{2.08} & \doracell{\textbf{46.85}}{1.72} & \doracell{87.66}{1.89} \\
\bottomrule
\end{tabular}
}
\newsavebox{\dorawidth}
\setlength{\tabcolsep}{0pt}
\sbox{\dorawidth}{\doratable}
\setlength{\tabcolsep}{\dimexpr(0.8\linewidth-\wd\dorawidth)/24\relax}
\doratable
}
\vspace{0.4pt}
\end{table*}

\begin{table*}[t]
\centering
\small
\setlength{\tabcolsep}{4pt}
\renewcommand{\arraystretch}{1.04}
\caption{\textbf{Earth-Bench results (Auto-Planning).} Accuracy by input type and trajectory metrics (\%); \emph{Eff}: agent\,/\,reference tool calls (closer to 1 is better). Baselines are from Earth-Agent~\cite{feng2026earthagent}; we use its evaluator. Bold/underline: best/second best.}
\label{tab:earthbench_ap}
\vspace{2pt}
{\fontsize{7.9}{9.5}\selectfont
\newcommand{\earthtable}{%
\begin{tabular}{lccccccccc}
\toprule
\textbf{Model} & \textit{Acc} & \textit{Spectrum} & \textit{Products} & \textit{RGB} & \textit{T-Any} & \textit{T-Ord} & \textit{T-EM} & \textit{ParAcc} & \textit{Eff} \\
\midrule
GPT-5         & \underline{65.99} & \underline{61.00} & \textbf{75.00} & \underline{59.32} & 68.74 & 57.71 & 44.97 & 26.11 & 2.36 \\
Gemini-2.5    & 52.23 & 52.00 & 62.50 & 47.46 & 58.04 & 45.31 & 31.32 & 17.26 & 3.00 \\
GPT-4o        & 43.72 & 37.00 & 54.55 & 45.76 & 65.65 & 50.76 & 46.26 & 26.55 & 2.12 \\
\midrule
Kimi-K2       & 50.61 & 38.00 & 62.50 & 54.24 & 71.03 & 57.57 & 42.11 & 25.90 & 1.85 \\
DeepSeek-V3.1 & 51.42 & 47.00 & 50.00 & 55.93 & \underline{78.31} & \underline{62.73} & \underline{48.54} & \textbf{30.81} & 2.61 \\
Qwen3-Max     & 50.20 & 45.00 & 56.82 & 49.15 & 69.56 & 53.28 & 37.02 & 21.83 & 1.88 \\
Seed-1.6      & 52.48 & 40.00 & 65.06 & 55.93 & 55.43 & 40.67 & 28.39 & 18.32 & 1.31 \\
LLaMA-4       & 44.94 & 36.00 & 60.23 & 37.29 & 16.51 & 2.45 & 1.70 & 1.30 & 0.29 \\
Qwen-Plus     & 42.51 & 33.00 & 53.41 & 42.37 & 52.04 & 30.75 & 11.69 & 9.12 & 1.51 \\
GLM-4.5v      & 32.86 & 33.33 & 43.18 & 16.95 & 42.48 & 28.57 & 14.12 & 11.02 & 1.71 \\
Mistral       & 29.96 & 24.00 & 36.36 & 30.51 & 27.73 & 11.78 & 9.13 & 7.24 & 0.96 \\
Qwen3-32B     & 20.65 & 12.00 & 27.27 & 25.42 & 39.76 & 21.56 & 9.51 & 8.17 & 2.73 \\
InternVL-3.5  & 26.72 & 19.00 & 36.36 & 25.42 & 8.83 & 3.87 & 2.02 & 1.46 & 0.12 \\
\midrule
\rowcolor{resulttint}
\ours-27B         & \textbf{71.26} & \textbf{66.67} & \underline{72.73} & \textbf{76.67} & \textbf{83.46} & \textbf{68.29} & \textbf{55.60} & \underline{28.57} & 2.01 \\
\bottomrule
\end{tabular}
}
\newsavebox{\earthwidth}
\setlength{\tabcolsep}{0pt}
\sbox{\earthwidth}{\earthtable}
\setlength{\tabcolsep}{\dimexpr(0.8\linewidth-\wd\earthwidth)/20\relax}
\earthtable%
}
\end{table*}

\subsection{Setup}
\label{sec:exp_setup}
\textbf{Baselines and implementation:} \looseness=-1 OpenEarthAgent baselines run as zero-shot single agents with a common prompt, action format, and the same tool implementations as \ours. The Qwen3.8-27B baseline uses our backbone without adapters or review. The planner and executor use separate rank-32 LoRA adapters, each trained for one epoch on a single GPU with learning rate $10^{-4}$ and effective batch size 32. Both decode greedily, with thinking enabled only for the planner. The reviewer samples at temperature 0.7 with a fixed seed, and execution is capped at 50 rounds per question. Open-weight baselines decode greedily with thinking where available, and commercial models use medium reasoning effort. Baselines, planner, and executor access imagery through tools; the reviewer also receives input images. The router uses a separately trained adapter.

\noindent\textbf{Evaluation metrics:} On OpenEarthAgent, GPT-5.5 scores non-generative answers against references (\emph{Ans}); \emph{Gen} requires a successful final call to the reference output tool. DORA and Earth-Bench use their own answer evaluators. Trajectory metrics measure reference agreement and call usage, not task correctness: tool coverage (\emph{T-Any}), order agreement (\emph{T-Ord}), normalized matching-prefix length (\emph{T-EM}), argument agreement (\emph{ParAcc}), and relative tool-call usage (\emph{Eff}). OpenEarthAgent and DORA use DORA-defined trajectory metrics~\cite{wang2026dora}; Earth-Bench follows Earth-Agent~\cite{feng2026earthagent}. \Cref{sec:supp_eval} specifies scoring rules, aggregation, and denominators.

\subsection{Main Results}
\label{sec:exp_main}
\begin{table*}[t]
\centering
\small
\renewcommand{\arraystretch}{1.04}
\caption{\textbf{Comparison with geo-specialized agents.} \textbf{(a)} OpenEarthAgent with its official evaluator (gpt-4o-mini judge); Earth-Agent-Pro results are from~\cite{lv2026earthagentpro}, and ``our setup'' rows are zero-shot single agents with our tools. \textbf{(b)} Earth-Bench accuracy (Auto-Planning); baselines are from the cited papers. All values in \%; each agent uses its own tools. In (a), bold/underline: best/second best per backbone.}
\label{tab:geo_agents}
\vspace{2pt}
{\fontsize{7.9}{9.5}\selectfont
\newcommand{\geotable}{%
\begin{tabular}{l<{\hspace{0.5em}}ccccccccc@{\hspace{1.2em}}l<{\hspace{0.5em}}c}
\toprule
\multicolumn{10}{c}{\textbf{(a) OpenEarthAgent}} & \multicolumn{2}{c}{\textbf{(b) Earth-Bench}} \\
\cmidrule(lr){1-10}\cmidrule(lr){11-12}
 & \multicolumn{2}{c}{Task Accuracy} & \multicolumn{4}{c}{Tool Selection F1} & \multicolumn{3}{c}{Tool-Order Fidelity} & & \\
\cmidrule(lr){2-3}\cmidrule(lr){4-7}\cmidrule(lr){8-10}
\textbf{Agent} & \textit{Ans.} & \textit{Gen.} & \textit{Per.} & \textit{Op.} & \textit{Logic} & \textit{GIS} & \textit{AnyOr.} & \textit{SameOr.} & \textit{Uni.} & \textbf{Agent} & \textit{Acc} \\
\midrule
Earth-Agent-Pro (GPT-5)~\cite{lv2026earthagentpro} & \underline{56.54} & \textbf{74.01} & \textbf{62.30} & \underline{55.68} & \textbf{35.15} & \underline{95.59} & \textbf{64.23} & \textbf{64.80} & \textbf{70.97} & RSure-Agent (GPT-5)~\cite{liu2026rsure} & 68.1 \\
GPT-5, our setup & \textbf{60.40} & \underline{72.41} & \underline{52.38} & \textbf{69.39} & \underline{15.02} & \textbf{98.07} & \underline{51.84} & \underline{51.59} & \underline{54.84} & RSure-Agent (GPT-5.5)~\cite{liu2026rsure} & \underline{70.2} \\
\cmidrule(lr){1-10}
Qwen3.5-9B, our setup & 46.28 & \underline{75.17} & 39.42 & \underline{61.31} & \underline{44.44} & 87.29 & 45.76 & 44.82 & 52.96 & OpenEarth-Agent (GPT-5)~\cite{zhao2026openearth} & 67.61 \\
Earth-Agent-Pro-9B (tuned)~\cite{lv2026earthagentpro} & \underline{47.06} & 72.99 & \textbf{57.70} & 44.79 & \textbf{44.80} & \underline{96.12} & \underline{70.58} & \underline{68.70} & \underline{73.95} & & \\
\rowcolor{resulttint}
\ours-9B & \textbf{58.36} & \textbf{84.14} & \underline{46.19} & \textbf{65.70} & 32.81 & \textbf{97.54} & \textbf{76.95} & \textbf{75.15} & \textbf{81.49} & \ours-27B & \textbf{71.26} \\
\bottomrule
\end{tabular}
}
\newsavebox{\geowidth}
\setlength{\tabcolsep}{0pt}
\sbox{\geowidth}{\geotable}
\setlength{\tabcolsep}{\dimexpr(0.9\linewidth-\wd\geowidth)/24\relax}
\geotable%
}
\vspace{-6pt}
\end{table*}

\noindent\textbf{OpenEarthAgent:} \ours obtains 82.22\% \emph{Ans} and 95.86\% \emph{Gen} (\cref{tab:main_results}). Answer accuracy exceeds GPT-5.5 by 5.11 percentage points (95\% CI [3.45, 6.86], $p<10^{-4}$) and the zero-shot Qwen3.8-27B backbone by 6.08 points (95\% CI [4.25, 8.01], $p<10^{-4}$). Relative to the backbone, \emph{T-EM} rises from 68.56\% to 78.07\% and \emph{ParAcc} from 56.96\% to 64.47\%. These answer gains come with closer agreement with reference tool calls and arguments.

\noindent\textbf{DORA v1.1:} Without further adapter training, \ours reaches 70.06\% macro-average accuracy (\cref{tab:dora_v11}), exceeding Claude Opus 4.8 by 5.37 points (95\% CI [3.42, 7.41], $p<10^{-4}$) and the zero-shot Qwen3.8-27B backbone by 6.50 points (95\% CI [4.37, 8.90], $p<10^{-4}$). Among the compared v1.1 agents, \ours scores highest on all five task dimensions and four trajectory-agreement metrics but has lower \emph{Eff} than the backbone (87.66\% versus 90.58\%).

\noindent\textbf{Earth-Bench:} \ours achieves 71.26\% Auto-Planning accuracy, compared with the published GPT-5 score of 65.99\% (\cref{tab:earthbench_ap}). Among the compared agents, it scores highest on spectral and RGB imagery and the three tool-sequence metrics; GPT-5 is stronger on remote-sensing products, and DeepSeek-V3.1 on parameter agreement. Its agent-to-reference tool-call ratio is lower than GPT-5's (2.01 versus 2.36). Baselines are reported by Earth-Agent~\cite{feng2026earthagent}; our run follows its answer extraction and subset split. These aggregate results do not permit a paired significance test.
\textbf{Geo-specialized agents:} The code of Earth-Agent-Pro~\cite{lv2026earthagentpro}, RSure-Agent~\cite{liu2026rsure}, and OpenEarth-Agent~\cite{zhao2026openearth} is not publicly available, so we use their published results and evaluation protocols (\cref{tab:geo_agents}). On OpenEarthAgent, we follow Earth-Agent-Pro in using the official evaluator (gpt-4o-mini judge), unlike \cref{tab:main_results}. Since Earth-Agent-Pro uses a 9B backbone, we also train \ours on Qwen3.5-9B~\cite{qwen2026qwen35} with our recipe, running all three roles on it with unchanged tools. In our setup, zero-shot Qwen3.5-9B is within 0.78 points of the tuned Earth-Agent-Pro-9B (46.28\% versus 47.06\% \emph{Ans}), and \ours-9B reaches 58.36\%, exceeding them both. On Earth-Bench, \ours-27B reaches 71.26\%, versus 70.2\% and 68.1\% for RSure-Agent (\mbox{GPT-5.5}, \mbox{GPT-5}) and 67.61\% for OpenEarth-Agent. \cref{sec:supp_terrascope} compares with Earth-Agent-Pro on TerraScope-Bench~\cite{shu2026terrascope}.

\newsavebox{\reviewcomparisonfigure}
\begin{lrbox}{\reviewcomparisonfigure}
\begin{minipage}{\columnwidth}
\captionsetup{type=figure}
\centering
\caption{\textbf{Review in single- and dual-agent systems.} Arrows show review gains in percentage points; dual roles share the indicated training regime. Tuned dual + review is \ours.}
\label{fig:ablation_architecture}
\includegraphics[width=0.9\linewidth]{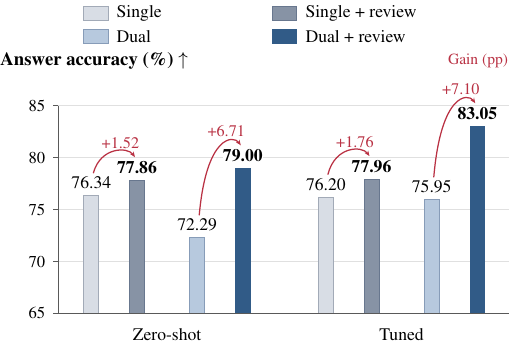}
\vspace{-18pt}
\end{minipage}
\end{lrbox}


\vspace{3pt}
\subsection{Agent Design Ablations}
\label{sec:exp_ablations}

We use a fixed random sample of 400 OpenEarthAgent records with updated tools for all agent ablations.
\noindent\emph{Ans} covers 351 text questions and \emph{Gen} covers 49 generation questions. Erroneous tool calls cover all 400 records.
\begin{table}[t]
\centering
\small
\setlength{\tabcolsep}{1.6pt}
\renewcommand{\arraystretch}{1.12}
\caption{\textbf{Training the planner and executor.} All variants run without review. Parentheses give changes relative to the first row; bold marks the best scores.}
\vspace{-5pt}
\label{tab:ablation_training}
\resizebox{0.9\linewidth}{!}{%
\begin{tabular*}{\linewidth}{@{\extracolsep{\fill}}llr@{\extracolsep{0pt}\hspace{3pt}}l@{\extracolsep{\fill}\hspace{3.2pt}}r@{}}
\toprule
\textbf{Planner} & \textbf{Executor} & \multicolumn{2}{c}{\emph{Ans}$\uparrow$} & Tool-error calls$\downarrow$ \\
\midrule
Zero-shot & Zero-shot & 72.29 & & 43~(ref.) \\
Zero-shot & Tuned & 74.76 & \textcolor{ForestGreen!70!black}{(+2.47)} & 28~(\textminus34.9\%) \\
Tuned & Zero-shot & 74.92 & \textcolor{ForestGreen!70!black}{(+2.63)} & 14~(\textminus67.4\%) \\
Tuned & Tuned & \textbf{75.95} & \textcolor{ForestGreen!70!black}{(+3.66)} & \textbf{5}~(\textminus88.4\%) \\
\bottomrule
\end{tabular*}
}
\vspace{-15pt}
\end{table}

\begin{figure}[!t]
\centering
\usebox{\reviewcomparisonfigure}
\end{figure}

\noindent\textbf{Does role-specific training help?} Tuning both roles improves both measures: \emph{Ans} rises from 72.29\% to 75.95\%, and erroneous tool calls fall by 88.4\% (\cref{tab:ablation_training}).
Single-role tuning adds 2.47-2.63 points, but planner tuning removes more erroneous calls (67.4\% versus 34.9\%). The comparison with in-context demonstrations given to both zero-shot roles appears in \cref{sec:supp_icl}.
\noindent\textbf{When does decomposition help?} Without review, the Planner-Executor does not improve over the single agent: it scores 72.29\% versus 76.34\% with zero-shot roles and 75.95\% versus 76.20\% with tuned roles (\cref{fig:ablation_architecture}). This agrees with prior work: planner-executor agents that follow static plans do not \mbox{consistently} \mbox{outperform} executor-only agents~\cite{prasad2024adapt,erdogan2025planandact}. Adding review raises \emph{Ans} by 6.71 and 7.10 points for the zero-shot and tuned Planner-Executor, but by only 1.52 and 1.76 for the single agents, suggesting that failure recovery is better grounded when an explicit plan is separated from its execution trajectory. \Cref{sec:supp_review} \mbox{reports} the effect of each review check. \Cref{sec:supp_review_commercial} reports the effect of \mbox{review on commercial models.}

\subsection{Perception Ablations}
\label{sec:exp_perception}

\begin{table}[t]
\centering
\small
\setlength{\tabcolsep}{6pt}
\renewcommand{\arraystretch}{1.10}
\caption{\textbf{Tools and review.} The trained planner and executor are fixed; $\times$ under tools denotes the original OpenEarthAgent tools. Parentheses give gains over the first row in percentage points.}
\label{tab:ablation_tools}
\resizebox{0.9\linewidth}{!}{%
\begin{tabular}{@{}ccr@{\hspace{3pt}}lr@{\hspace{3pt}}l@{}}
\toprule
Updated tools & Reviewer & \multicolumn{2}{c}{\emph{Ans}$\uparrow$} & \multicolumn{2}{c}{\emph{Gen}$\uparrow$} \\
\midrule
$\times$ & $\times$ & 68.28 & & 87.76 & \\
\ding{51} & $\times$ & 75.95 & \textcolor{ForestGreen!70!black}{(+7.67)} & 89.80 & \textcolor{ForestGreen!70!black}{(+2.04)} \\
$\times$ & \ding{51} & 72.20 & \textcolor{ForestGreen!70!black}{(+3.92)} & 89.80 & \textcolor{ForestGreen!70!black}{(+2.04)} \\
\ding{51} & \ding{51} & \textbf{83.05} & \textcolor{ForestGreen!70!black}{(+14.77)} & \textbf{93.88} & \textcolor{ForestGreen!70!black}{(+6.12)} \\
\bottomrule
\end{tabular}
}
\end{table}

\begin{table}[t]
\centering
\small
\setlength{\tabcolsep}{2.8pt}
\renewcommand{\arraystretch}{1.12}
\caption{\textbf{Detection router.} Utility ($\times100$) on 2,452 requests: a single box matching at IoU 0.5 for single-object and referring queries, F1 at IoU 0.5 for lists, and an empty output for absent queries. Oracle picks the best candidate per request. Bold and underline: best and second-best non-oracle results. A dash marks an unavailable candidate (RSCoVLM is optical-only), scored as zero.}
\label{tab:ablation_router}
\resizebox{0.9\linewidth}{!}{%
\begin{tabular*}{\linewidth}{@{\extracolsep{\fill}}lrrrrrr@{}}
\toprule
Method & All & List & Single & Ref. & Absent & SAR \\
\midrule
GroundingDINO & 13.5 & 14.2 & 10.3 & 15.9 & 11.0 & 10.0 \\
RSCoVLM & 45.5 & 46.2 & 31.5 & \textbf{67.9} & \textbf{69.9} & -- \\
\midrule
Zero-shot router & \underline{57.0} & \underline{63.9} & \underline{44.5} & 58.8 & 58.4 & \textbf{30.6} \\
\textbf{Trained router} & \textbf{61.1} & \textbf{68.4} & \textbf{50.0} & \underline{66.2} & \underline{60.3} & \underline{29.4} \\
\midrule
\emph{Oracle} & \emph{71.1} & \emph{75.5} & \emph{58.2} & \emph{73.7} & \emph{100.0} & \emph{35.3} \\
\bottomrule
\end{tabular*}
}
\end{table}

\begin{table}[t]
\centering
\small
\setlength{\tabcolsep}{2.4pt}
\renewcommand{\arraystretch}{1.08}
\caption{\textbf{Structured change evidence.} 651 count, 318 box, and 31 centroid queries. \emph{Overall} averages per-question scores: exact count, box F1 at IoU 0.5, or centroid F1 within 8\,px; unparsed answers score zero. $\pm1$: count within one building; MAE over parsed count answers. Scene + Qwen reads the image pair; Table + Qwen reads our building table. Percentages except MAE.}
\label{tab:ablation_change}
\resizebox{0.9\linewidth}{!}{%
\begin{tabular}{lrrrrr}
\toprule
 & & \multicolumn{3}{c}{Count} & Box \\
\cmidrule(lr){3-5}
Evidence / reader & Overall$\uparrow$ & Exact$\uparrow$ & $\pm1\uparrow$ & MAE$\downarrow$ & F1$\uparrow$ \\
\midrule
TEOChat & 27.69 & 38.25 & 52.07 & 40.13 & 5.00 \\
Scene + Qwen & 43.55 & 41.17 & 49.31 & 14.59 & 48.18 \\
\textbf{Table + Qwen} & \textbf{54.86} & \textbf{47.00} & \textbf{62.21} & \textbf{6.11} & \textbf{70.13} \\
\bottomrule
\end{tabular}
}
\vspace{-6pt}
\end{table}

\begin{table}[t]
\centering
\small
\setlength{\tabcolsep}{2.5pt}
\renewcommand{\arraystretch}{1.08}
\caption{\textbf{Region attributes: prompt and views.} Color ($n=145$), heading (143), and damage (200; post-event imagery, xBD labels). Exact: the answer names the labeled color, one of eight compass headings, or the xBD damage class; $\pm45^\circ$: same or neighboring heading; $\pm1$: within one damage class. Original: the OpenEarthAgent prompt on the box crop, with an answer line added; deployed: our prompt. Multi-view: whole image, surroundings, and close-up. Missing answer lines count as incorrect.}
\label{tab:ablation_attributes}
\resizebox{0.9\linewidth}{!}{%
\begin{tabular}{lrrrrr}
\toprule
 & Color & \multicolumn{2}{c}{Heading} & \multicolumn{2}{c}{Damage} \\
\cmidrule(lr){3-4}\cmidrule(lr){5-6}
Views / prompt & Exact & Exact & $\pm45^\circ$ & Exact & $\pm1$ \\
\midrule
Crop / original & 86.21 & 56.64 & 69.23 & 32.50 & 64.50 \\
Crop / deployed & 90.34 & 72.73 & 81.12 & 17.50 & 36.50 \\
\textbf{Multi-view / deployed} & \textbf{92.41} & \textbf{81.82} & \textbf{89.51} & \textbf{36.50} & \textbf{70.00} \\
\bottomrule
\end{tabular}
}
\vspace{-6pt}
\end{table}

\noindent\textbf{Do updated tools help independently of review?} With the trained planner and executor fixed, updated tools raise \emph{Ans} by 7.67 points without review and by 10.85 points with review (\cref{tab:ablation_tools}). Review also gains more with the updated tools (7.10 versus 3.92 points), and the two changes together add 14.77 points. The ablations below evaluate each updated tool on its own task; the OCR ablation is in \cref{sec:supp_ocr}.
\noindent\textbf{Detection router:} The trained router reaches 61.1 utility, compared with 13.5 for GroundingDINO, the original OpenEarthAgent detector, and 45.5 for RSCoVLM, the strongest individual detector (\cref{tab:ablation_router}). With identical candidates, it also exceeds zero-shot routing (57.0), so the gain is not from the candidate pool alone. See \cref{sec:supp_router} for the full comparison, including rule-based selection.
\noindent\textbf{Structured change evidence:} Our building-table pipeline raises \emph{Overall} from 27.69\% for TEOChat, the original OpenEarthAgent change tool, to 54.86\%, and exceeds Qwen reading the image pair directly (43.55\%; \cref{tab:ablation_change}). Count MAE falls from 40.13 to 6.11 buildings, and box F1 rises from 5.00\% to 70.13\%. These results evaluate the complete localization, damage-prediction, and answer pipeline, rather than the table representation alone.
\par\noindent\looseness=1 
\textbf{Region attributes:} The baseline is the original OpenEarthAgent tool's setting: the box crop with a generic description prompt, run on the same model. On identical crops, our deployed prompt improves color and heading but lowers exact damage accuracy from 32.50\% to 17.50\% (\cref{tab:ablation_attributes}). Adding the whole image and surroundings raises heading accuracy from 72.73\% to 81.82\% and damage accuracy to 36.50\%. The damage gain includes improved parseability as well as label agreement.

\subsection{LoRA Rank Selection}
\label{sec:exp_sensitivity}

\looseness=1 
We compare LoRA ranks 16 and 32 without review using disjoint subsets of the OpenEarthAgent training split: 5,000 training and 300 validation samples. Rank 32 for both roles leads all metrics (\cref{tab:ablation_rank}), so we use this setting. Validation comparisons of single and dual agents across training and review settings support our system choice (\cref{sec:supp_system_selection}).

\par\noindent\begin{minipage}{\linewidth}
\captionsetup{type=table,aboveskip=4pt,belowskip=4pt}
\centering
\small
\setlength{\tabcolsep}{4pt}
\renewcommand{\arraystretch}{1.08}
\caption{\textbf{LoRA-rank sensitivity.} \emph{Ans}/\emph{Gen} in \%. Parentheses give changes relative to the first row;
bold marks the best scores.}
\label{tab:ablation_rank}
\resizebox{0.9\linewidth}{!}{%
\begin{tabular}{ccrrr}
\toprule
Planner rank & Executor rank & \emph{Ans}$\uparrow$ & \emph{Gen}$\uparrow$ & Tool-error calls$\downarrow$ \\
\midrule
16 & 16 & 58.92 & 92.94 & 95 (ref.) \\
16 & 32 &  59.23 & 92.94 & 82 (\textminus 13.68\%)\\ 
32 & 16 & \underline{60.68} & \underline{94.12} & \underline{66} (\textminus 30.53\%) \\ 32 & 32 & \textbf{61.11} & \textbf{96.47} & \textbf{53} (\textminus 44.21\%) \\ 
\bottomrule
\end{tabular}}
\end{minipage}\par


\section{Conclusion}
\label{sec:conclusion}


We present \ours, a geospatial plan-execute-review framework with a frozen reviewer for targeted re-execution and re-planning. 
Ablations show larger review gains in the dual-agent setup than in tested single agents, while perception upgrades improve accuracy with and without review. 
The same adapters transfer to DORA and Earth-Bench without further training. These findings support explicit planning, evidence-grounded review, and improved perception for reliable geospatial tool use. 
Small-object perception remains a limitation; future work will improve it and extend sensor coverage.

\FloatBarrier
\section*{LLM Usage Statement}
We used Claude (Anthropic) through Claude Code and OpenAI models through Codex to assist with research implementation, analysis, and manuscript preparation.
This assistance included developing and debugging training, inference, evaluation, and analysis scripts; checking reported values against experiment outputs; and exploring supplementary analyses and qualitative examples.
The tools also assisted with drafting and revising text for clarity, grammar, and consistency.
The authors designed the method and experiments, reviewed the resulting code, text, and analyses, and take full responsibility for the paper.

{
    \small
    \bibliographystyle{ieeenat_fullname}
    \bibliography{main}
}

\clearpage
\flushbottom 
\appendix
\crefalias{section}{appendix}
\crefalias{subsection}{appendix}
\crefname{appendix}{Appendix}{Appendices}
\Crefname{appendix}{Appendix}{Appendices}
\setcounter{figure}{0}
\renewcommand{\thefigure}{S\arabic{figure}}
\renewcommand{\theHfigure}{supp.\arabic{figure}}
\setcounter{table}{0}
\renewcommand{\thetable}{S\arabic{table}}
\renewcommand{\theHtable}{supp.\arabic{table}}
\maketitlesupplementary


\section{Recovery Settings}
\label{sec:supp_recovery}
\cref{tab:supp_recovery} lists the intervention limits, retained state, and fallbacks of the reviewer. The same settings apply to every benchmark.
\begin{table}[t]
\centering
\small
\renewcommand{\arraystretch}{1.12}
\caption{\textbf{Recovery settings.} Intervention limits, retained state, and fallbacks used in all reported runs of \ours.}
\label{tab:supp_recovery}
\begin{tabular}{@{}>{\raggedright\arraybackslash}p{0.28\linewidth}>{\raggedright\arraybackslash}p{0.66\linewidth}@{}}
\toprule
Setting & Value \\
\midrule
Plan check & Once, before execution. A detected problem triggers one re-plan before any tool runs. \\
Tool-result reviews & At most 4 per question. \\
Re-executions & At most 2 per plan step. \\
Re-plans during execution or after the answer check & At most 1 per question. \\
State retained after a re-plan & A revised plan is generated from the original question and input context, the reviewer's note, and up to 6 failed calls. Execution restarts on the revised plan, and identical calls reuse their earlier results. \\
Answer check & An initial check can reopen execution; the original and revised answers are compared. A second check can reopen execution once more, followed by another comparison. \\
When limits are reached & A re-plan request beyond the limit becomes an answer revision. With five rounds left, the executor is told to answer; a run that reaches the 50-round limit gets one final round to answer from its results. \\
\bottomrule
\end{tabular}
\end{table}

\section{Tool Pipelines}
\label{sec:supp_tools}

\subsection{Query-Conditioned Detection Router}
\label{sec:supp_tools_router}
\begin{figure*}[t]
    \centering
    \includegraphics[width=\textwidth]{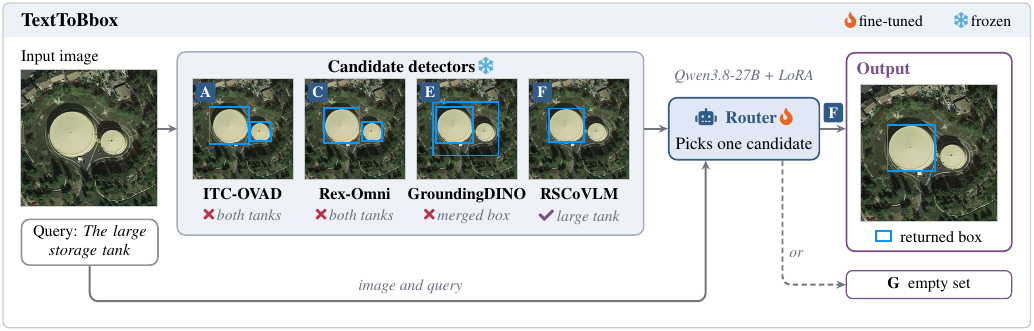}
    \caption{\textbf{Query-conditioned detection router.} Frozen detectors propose candidate boxes, and the fine-tuned router, given the image and the query, picks one candidate or the empty set (G); four candidates of a router validation example are shown. Only RSCoVLM (F) isolates the large tank, and its box is returned unchanged.}
    \label{fig:supp_router}
\end{figure*}

\texttt{TextToBbox} receives an image and a text query that may name an object class or describe one specific object. Detectors built for different tasks succeed on different queries and sensors, so a fixed detector can miss the query's constraints; in \cref{fig:supp_router}, three detectors return both storage tanks for a query about the large one. The tool therefore runs a pool of frozen detectors as candidates: ITC-OVAD~\cite{wei2024rtovad}, LAE-DINO~\cite{pan2025laedino}, Rex-Omni~\cite{jiang2026rexomni}, SAM3~\cite{carion2026sam3}, GroundingDINO~\cite{liu2024groundingdino}, and RSCoVLM~\cite{li2026rscovlm}. The router, Qwen3.8-27B~\cite{qwen2026qwen38} with a LoRA adapter trained as described in \cref{sec:supp_training_router}, sees the image, the query, and one overlay per candidate that returned boxes, and answers with one option letter: a candidate or the empty set. It selects boxes but never edits them, so every returned box comes from a detector, and the empty option lets it reject all candidates when the requested object is absent. The selected boxes are returned to the executor.

\subsection{Building-Level Change Detection}
\label{sec:supp_tools_change}
\begin{figure*}[t]
    \centering
    \includegraphics[width=\textwidth]{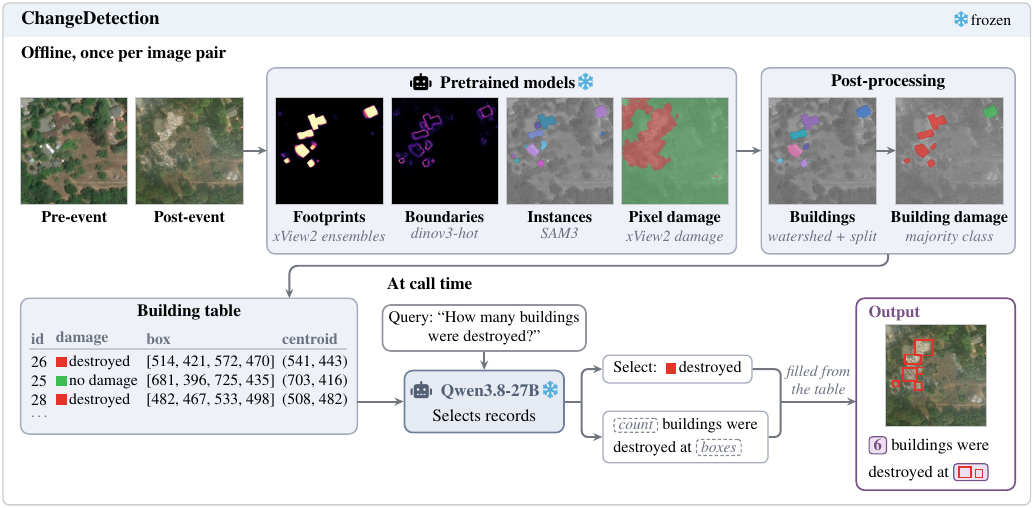}
    \caption{\textbf{Building-level change detection.} Offline, published models predict building footprints, boundaries, instance masks, and per-pixel damage for each image pair; post-processing separates individual buildings and assigns each its majority damage class, which gives the building table. At call time, the frozen backbone selects records and writes an answer template, and the tool fills in the count and boxes of the selected records. Thumbnails show the actual outputs for part of one xBD image pair.}
    \label{fig:supp_change}
\end{figure*}

\Cref{fig:supp_change} outlines \texttt{ChangeDetection}. It keeps the interface of the original TEOChat tool~\cite{irvin2025teochat}, a query and the pre- and post-event images, but answers from a table of buildings built offline, once per image pair, with published models and no further training. Localization networks of the first- and second-place xView2 solutions~\cite{durnov2020xview2first,seferbekov2020xview2second} find building pixels, and the first-place damage networks classify them into the four xBD damage classes~\cite{gupta2019xbd}. Boundaries from the dinov3-hot footprint model~\cite{dinov3hot2026} and SAM3 building masks~\cite{carion2026sam3} split these pixels into individual buildings. Damage predictions are aggregated within each instance, and each building takes the majority class of its pixels. The output has one record per building, with the building's box, area, centroid, damage class, and confidence.

At call time, the frozen Qwen3.8-27B backbone~\cite{qwen2026qwen38} receives both images, the building table, and the query, and selects the relevant records instead of writing counts or coordinates itself. The selection is either a filter, such as all destroyed buildings or all buildings in the left half of the image, or the IDs of records for buildings it identifies in the images. The model also writes the answer as a template with placeholders for the count, boxes, or centroids, such as ``\texttt{\{count\}} buildings were destroyed.'' Programmatic operations then compute the requested counts and coordinates from the selected records and fill in the template.

\subsection{Region-Attribute Description}
\label{sec:supp_tools_rad}
\begin{figure*}[t]
    \centering
    \includegraphics[width=\textwidth]{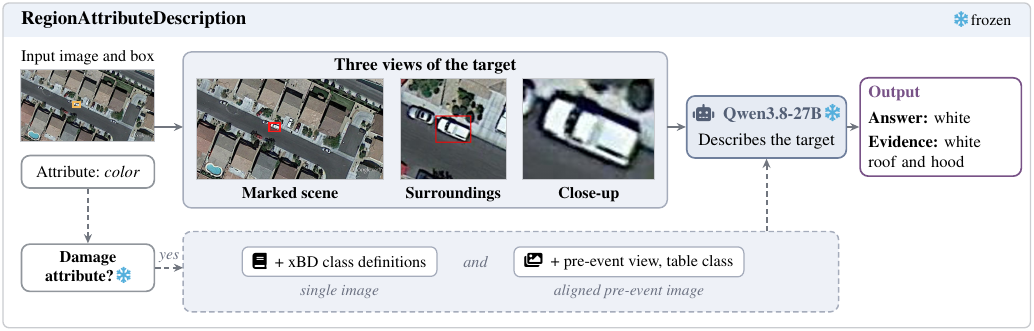}
    \caption{\textbf{Region-attribute description.} The frozen backbone answers from three views of the queried box; for damage attributes, the prompt adds class definitions and, with an aligned pre-event image, the pre-event view and the building's damage class from the building table.}
    \label{fig:supp_rad}
\end{figure*}

\Cref{fig:supp_rad} shows the \texttt{RegionAttributeDescription} pipeline. The original tool describes the attribute from the box crop alone. Ours keeps the interface (image, box, and attribute) and gives the frozen Qwen3.8-27B backbone~\cite{qwen2026qwen38} three views: the whole scene with the box outlined, the surroundings of the box, and a close-up of the target. The surroundings add context such as roads, water, or debris. The model returns a short answer with its visual evidence, or states that the views do not show the attribute.

When a separate backbone call judges that the attribute concerns damage, the prompt adds the xBD damage-class definitions~\cite{gupta2019xbd}. If a pre-event image of the same scene is also given, the prompt adds the same surroundings in the pre-event image as a fourth view and, when available, the building's damage class from the \texttt{ChangeDetection} table (\cref{sec:supp_tools_change}) as a hint.

\section{Training Configurations}
\label{sec:supp_training}

\subsection{Planner and Executor Adapters}
\label{sec:supp_training_adapters}
\Cref{tab:supp_train_adapters} lists the training configuration of the planner and executor adapters, $\phi_P$ and $\phi_E$ (\cref{sec:training}). Both adapters share one recipe on the frozen backbone and differ only in their data: the planner learns the global plan from the question and input context, and the executor learns every response of its trajectory, with tool observations as inputs. Training is text-only, and the loss covers only the assistant turns. At inference, the planner reasons before writing the plan, while the executor responds without a separate thinking trace.
\begin{table*}[t]
\centering
\small
\renewcommand{\arraystretch}{1.1}
\begin{minipage}[t]{0.485\textwidth}
\centering
\caption{\textbf{Planner and executor adapter training.}}
\label{tab:supp_train_adapters}
\begin{tabular}{@{}ll@{}}
\toprule
Setting & Value \\
\midrule
Backbone & Qwen3.8-27B~\cite{qwen2026qwen38}, frozen \\
Adapter & LoRA~\cite{hu2022lora}, rank 32, $\alpha=64$, dropout 0 \\
Adapted layers & Full-attention and MLP projections \\
Optimizer & 8-bit AdamW, weight decay 0 \\
Learning rate & $10^{-4}$, 5\% warmup, cosine decay \\
Batch size & 32 (2 $\times$ 16 accumulation steps) \\
Training length & 1 epoch (455 updates) \\
Max.\ sequence length & 8,192 tokens \\
Loss & Cross-entropy on assistant turns \\
Hardware & One NVIDIA H200 per adapter \\
Training time & 4.8\,h (planner), 6.9\,h (executor) \\
\bottomrule
\end{tabular}
\end{minipage}\hfill
\begin{minipage}[t]{0.485\textwidth}
\centering
\caption{\textbf{Detection-router training.}}
\label{tab:supp_train_router}
\begin{tabular}{@{}ll@{}}
\toprule
Setting & Value \\
\midrule
Backbone & Qwen3.8-27B~\cite{qwen2026qwen38}, frozen \\
Adapter & LoRA~\cite{hu2022lora}, rank 16, $\alpha=32$, dropout 0.05 \\
Adapted layers & Full- and linear-attention and MLP projections \\
Target & Softmax of option utilities ($\tau=0.2$) \\
Loss & KL divergence over option letters \\
Optimizer & AdamW, weight decay 0.01 \\
Learning rate & $2\times10^{-5}$, 3\% warmup, cosine (600 updates) \\
Batch size & 32 \\
Training length & 420 updates ($\approx$0.7 epoch) \\
Hardware & Two NVIDIA H200 \\
Training time & 14.6\,h (16.9\,h with validation) \\
\bottomrule
\end{tabular}
\end{minipage}
\end{table*}

\subsection{Detection Router}
\label{sec:supp_training_router}
\Cref{tab:supp_train_router} lists the settings of the router adapter. Each training request is rendered in the inference format of \cref{sec:supp_tools_router}: the image, one overlay per candidate with boxes, and the request. Every selectable option is scored against the reference annotation, with the empty set scoring only when the reference is empty, and the scores define a soft target over the option letters. The loss is the KL divergence between this target and the router's distribution over the letters. Validation runs every 60 updates on held-out requests, and the checkpoint with the highest validation utility is used.

\section{Training Data Construction}
\label{sec:supp_data}
\begin{figure}[!ht]
    \centering
    \includegraphics[width=\linewidth]{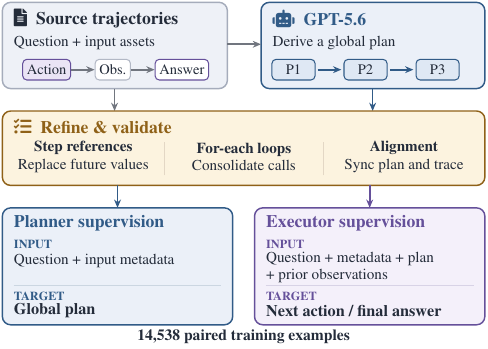}
    \caption{\textbf{Dataset construction.} A shared refined plan links both training sets. Observed values remain in the executor history and are replaced by step references in planner targets.}
    \label{fig:data_pipeline}
\end{figure}

\Cref{fig:data_pipeline} illustrates how we build the paired planner and executor examples of \cref{sec:data} from the OpenEarthAgent training trajectories~\cite{shabbir2026openearthagent}. Each trajectory holds a question, its input files, and a single-agent run: an opening thought, alternating tool calls and observations, and the final answer. GPT-5.6~\cite{openai2026gpt56} derives a global plan from each question and its trajectory. Values that only execution reveals, such as boxes, counts, artifact IDs, and computed results, are replaced by references to the steps that produce them, and repeated per-object calls become one for-each step over an earlier result. Each step names one tool, and the last step is Terminate; plans have 5.2 steps on average and at most 9, and 49.4\% contain a for-each step.

Planner examples pair the question and its input metadata (modality, image count, and image type) with a target consisting of the opening thought and the global plan (\cref{fig:supp_plan_example}b). Executor examples prepend the same question, metadata, and plan to the cleaned trajectory: each of the 86,944 responses is labeled with its active step, and observations enter as user turns, so observed values remain in the history. The inputs comprise 10,377 single images, 3,142 questions without imagery, 726 GeoTIFFs, and 293 image pairs.

\noindent\textbf{Verification:} Automatic checks confirm valid JSON, known tools, backward step references, identical plans in both examples, and calls that follow the plan's steps and tools; we also review the examples manually.

\noindent\textbf{Free-text thoughts:} A free-text thought is the opening thought of the OpenEarthAgent single-agent trajectory, unchanged, which we adapt as the plan in ablation~\ref{sec:supp_plan_representation}: the planner target is this thought alone, the executor receives it in place of the step list, and executor responses carry no step labels (\cref{fig:supp_plan_example}a).

\begin{figure}[t]
\centering
\footnotesize
\tcbset{exbox/.style={enhanced,colback=black!4,boxrule=.6pt,arc=2pt,left=5pt,right=5pt,top=3pt,bottom=3pt,
 toptitle=2pt,bottomtitle=2pt,fonttitle=\bfseries\footnotesize,coltitle=white,fontupper=\footnotesize\raggedright,
 before skip=0pt,after skip=4pt}}
\begin{tcolorbox}[exbox,colframe=black!55,colbacktitle=black!55,title={(a) Free-text thought}]
\textbf{Planner target:} ``Plan: (1) Use TextToBbox to detect all airplanes. (2) Use RegionAttributeDescription to
determine the color of each detected airplane. (3) DrawBox around the airplane that is black.''\par\smallskip
\textbf{Executor:} receives this thought; its responses carry no step label.
\end{tcolorbox}
\begin{tcolorbox}[exbox,colframe=promptplan,colbacktitle=promptplan,title={(b) Step-by-step plan (ours)}]
\textbf{Planner target:} the same thought, followed by\par\smallskip
\begin{tabular}{@{}l@{\hspace{4pt}}>{\raggedright\arraybackslash}p{0.83\linewidth}@{}}
P1 & \textit{TextToBbox}: Detect all image regions matching `airplane' and return their bounding boxes.\\[1pt]
P2 & \textit{RegionAttributeDescription}: For each bounding box returned by P1, in detection order, call
RegionAttributeDescription once to describe its requested visual attribute.\\[1pt]
P3 & \textit{DrawBox}: Using the bounding boxes returned by P1 and the ordered attribute descriptions returned by P2,
select the candidate requested by the user and draw its bounding box annotation.\\[1pt]
P4 & \textit{Terminate}: Using the output returned by P3, provide the final answer to the user request.
\end{tabular}\par\smallskip
\textbf{Executor:} labels every response with its step, \eg P1: TextToBbox(``airplane'') $\to$ four boxes; P2:
RegionAttributeDescription on the first box, then on each of the others.
\end{tcolorbox}
\vspace{2pt}
\caption{\textbf{Plan representations} for the training question ``Can you draw a box around the black airplane?''
(single image). (a) The OpenEarthAgent single-agent thought, adapted as the plan.
(b) Our target adds step identifiers, one tool per step, and references to earlier results, including a for-each step
over the boxes of P1.}
\label{fig:supp_plan_example}
\end{figure}

\section{Evaluation Protocol}
\label{sec:supp_eval}
\noindent\textbf{OpenEarthAgent:} We evaluate the 1,169 released test questions. The 145 questions whose reference trajectory ends with an output tool are generative. For the other 1,024, GPT-5.5 (medium reasoning effort) grades the final answer against the reference from 0 to 1 with the benchmark's rubric; \emph{Ans} is the mean grade, with 0 for a missing answer. \emph{Gen} is the share of generative questions whose last call is the reference output tool and succeeds. \Cref{tab:geo_agents}(a) instead applies the official evaluator unchanged, including its gpt-4o-mini judge and tool metrics~\cite{shabbir2026openearthagent}.

\noindent\textbf{DORA v1.1:} The official evaluator scores each answer field by rule (numerical tolerance, exact or set match, rank correlation, IoU or distance threshold), without an LLM judge. A task scores the mean of its fields, and an unanswered task scores 0. T1--T5 average the tasks of each tier, and the DORA score is the unweighted mean of the five tiers. The unranked Gold Trajectory row executes the reference tool sequences.

\noindent\textbf{Earth-Bench:} We evaluate the 247 released test questions. The official extractor reads the option letter from the final answer, and \emph{Acc} is the share of these questions where it matches the reference letter; unanswered questions count as wrong.

\noindent\textbf{Trajectory metrics:} \Cref{tab:supp_eval} gives the per-question definitions of DORA~\cite{wang2026dora} and Earth-Agent~\cite{feng2026earthagent}. Scores are averaged over all 1,169 OpenEarthAgent questions, over the 515 DORA tasks within each tier and then across tiers, and over the 247 Earth-Bench questions.
\begin{table}[t]
\centering
\small
\renewcommand{\arraystretch}{1.15}
\setlength{\tabcolsep}{4pt}
\caption{\textbf{Trajectory metrics} of DORA~\cite{wang2026dora} (OpenEarthAgent, DORA) and
Earth-Agent~\cite{feng2026earthagent} (Earth; Earth-Bench). $R$, $A$: reference and agent tool calls, without the answer.}
\label{tab:supp_eval}
\begin{tabular}{@{}ll>{\raggedright\arraybackslash}p{0.68\linewidth}@{}}
\toprule
Metric & Source & Definition \\
\midrule
\emph{T-Any} & both & $|\mathrm{set}(A)\cap\mathrm{set}(R)|\,/\,|\mathrm{set}(R)|$ \\
\midrule
\emph{T-Ord} & DORA & Longest common subsequence of tools $/\,|R|$ \\
 & Earth & Largest $k$ such that the first $k$ tools of $R$ appear in order in $A$, $/\,|R|$ \\
\midrule
\emph{T-EM} & both & Longest common prefix of $A$ and $R$, $/\,|R|$ \\
\midrule
\emph{ParAcc} & DORA & Per-step argument matching, given the correct tool, $/\,|R|$ \\
 & Earth & Longest prefix with identical tools and arguments, $/\,|R|$ \\
\midrule
\emph{Eff} & DORA & $|R|\,/\max(|A|,|R|)$ \\
 & Earth & $|A|\,/\,|R|$ \\
\bottomrule
\end{tabular}
\end{table}


\section{Comparison on TerraScope-Bench}
\label{sec:supp_terrascope}
We follow the evaluation protocol of Earth-Agent-Pro~\cite{lv2026earthagentpro} on TerraScope-Bench~\cite{shu2026terrascope}. The protocol uses the 3,549 released questions, which cover five land-cover tasks on 10\,m Sentinel-2 RGB images, in open-ended form: the answer options are removed, and the model answers directly, as in Earth-Agent-Pro. A non-numerical answer is correct when it matches the reference, and a numerical answer when its relative error to the ground-truth value is below 15\%; the average accuracy is weighted by the number of questions per task. Since Earth-Agent-Pro's scorer is not released, we apply these rules with our own implementation.

For these questions, we add a land-cover segmentation tool that reports the area and share of each class and the adjacency and distance between classes. It is a SegFormer-B5 trained on SatlasPretrain land-cover labels over ChatEarthNet images, excluding tiles near the benchmark images. \Cref{tab:supp_terrascope} reports the results. \ours-9B reaches 69.01\% average accuracy, compared with 50.58\% for Earth-Agent-Pro (Qwen3.5-9B) and 42.60\% for TerraScope. The gains come from boundary detection, ranking, coverage, and area; distance measurement stays below 6\% for every method.

\begin{table}[t]
\centering
\small
\setlength{\tabcolsep}{3pt}
\renewcommand{\arraystretch}{1.1}
\caption{\textbf{TerraScope-Bench, open-ended.} Accuracy (\%) under the protocol of Earth-Agent-Pro~\cite{lv2026earthagentpro}; question counts are in parentheses. Our Avg.\ is question-weighted; baseline scores and averages are reproduced as reported by Earth-Agent-Pro. Bold: best; underline: second best.}
\label{tab:supp_terrascope}
\resizebox{\linewidth}{!}{%
\begin{tabular}{@{}lrrrrrr@{}}
\toprule
 & Bound. & Rank. & Cov. & Area & Dist. & \\
Model & (855) & (855) & (855) & (855) & (129) & Avg. \\
\midrule
GeoChat & 57.54 & 58.83 & 12.16 & 0.12 & 0.78 & 31.02 \\
TEOChat~\cite{irvin2025teochat} & 56.14 & 65.85 & 7.25 & 0.12 & 0.00 & 31.16 \\
EarthDial & 55.09 & 52.98 & 7.02 & 0.00 & 0.00 & 27.73 \\
LHRS-Bot & 55.20 & 56.73 & 8.07 & 1.55 & 0.00 & 28.97 \\
EarthMind & 54.85 & 59.77 & 12.28 & 4.65 & 0.00 & 30.74 \\
TerraScope~\cite{shu2026terrascope} & 66.20 & 69.94 & \underline{40.70} & 0.00 & 0.00 & 42.60 \\
\midrule
Earth-Agent-Pro (GPT-5) & \underline{66.43} & 70.64 & 40.35 & \underline{31.58} & \underline{1.55} & 50.41 \\
Earth-Agent-Pro (Qwen3.5-9B) & \underline{66.43} & \underline{71.35} & 40.35 & \underline{31.58} & \underline{1.55} & \underline{50.58} \\
\ours-9B (ours) & \textbf{86.32} & \textbf{84.56} & \textbf{60.35} & \textbf{54.39} & \textbf{5.43} & \textbf{69.01} \\
\bottomrule
\end{tabular}}
\end{table}

\section{Additional Agent Design Ablations}
Unless stated otherwise, these comparisons use the same fixed sample of 400 OpenEarthAgent records and updated tools as \cref{sec:exp_ablations}. \emph{Ans} covers 351 text questions; tool-error counts use all 400 records, including 49 generation questions.

\subsection{Fine-Tuning versus In-Context Learning}
\label{sec:supp_icl}
\begin{figure}[!ht]
\centering
\includegraphics[width=0.85\linewidth]{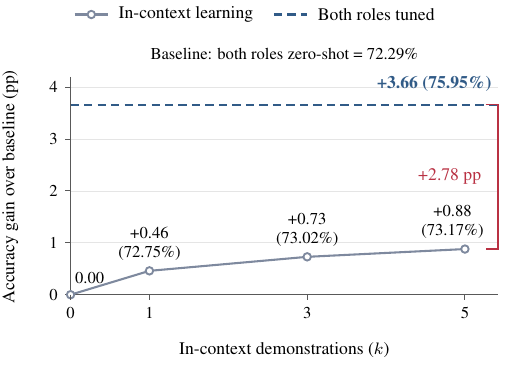}
\caption{\textbf{Fine-tuning versus in-context learning.} Without fine-tuning, both roles receive $k$ demonstrations; the dashed line shows both roles tuned. Gains are in percentage points over the zero-shot baseline; parentheses give absolute accuracy. All settings omit review; \emph{Ans} covers 351 text questions.}
\label{fig:ablation_icl}
\end{figure}

Without fine-tuning, we provide both roles with $k$ = 0, 1, 3, or 5 fixed training demonstrations and disable review. Five-shot ICL reaches 73.17\% \emph{Ans}, compared with 72.29\% without demonstrations and 75.95\% when both roles are tuned (\cref{fig:ablation_icl}). The comparison favors fine-tuning over the tested demonstration configurations, not all possible ICL strategies.

\subsection{Incremental Reviewer Checks}
\label{sec:supp_review}
We enable checks cumulatively (\cref{tab:ablation_review}). With tuned roles, plan review raises \emph{Ans} from 75.95\% to 80.42\%. Adding tool-result review brings it to 80.70\%, and answer review to 83.05\%. Zero-shot roles show the same pattern: the larger increments arise from plan and answer checks. These increments are conditional on the preceding checks.

\begin{table}[!ht]
\centering
\small
\setlength{\tabcolsep}{2pt}
\renewcommand{\arraystretch}{1.12}
\caption{\textbf{Incremental reviewer checks.} Both planner and executor are either zero-shot or tuned. Checks are enabled cumulatively from top to bottom. \emph{Ans} is accuracy (\%); $\Delta$ is the gain over the preceding row in percentage points.}
\label{tab:ablation_review}
\resizebox{0.9\linewidth}{!}{%
\begin{tabular*}{\linewidth}{@{\extracolsep{\fill}}lrrrr@{}}
\toprule
& \multicolumn{2}{c}{\shortstack{Both roles\\zero-shot}} & \multicolumn{2}{c}{\shortstack{Both roles\\tuned}} \\
\cmidrule(lr){2-3}\cmidrule(l){4-5}
Checks (cumulative) & \emph{Ans}$\uparrow$ & $\Delta$ & \emph{Ans}$\uparrow$ & $\Delta$ \\
\midrule
No review & 72.29 & --- & 75.95 & --- \\
\hspace*{0.8em}+ Plan check & 76.44 & +4.15 & 80.42 & +4.47 \\
\hspace*{1.6em}+ Tool-result check & 76.51 & +0.07 & 80.70 & +0.28 \\
\hspace*{2.4em}+ Answer check & \textbf{79.00} & +2.49 & \textbf{83.05} & +2.35 \\
\bottomrule
\end{tabular*}
}
\end{table}

\begin{table*}[!t]
\centering
\small
\setlength{\tabcolsep}{3pt}
\renewcommand{\arraystretch}{1.12}
\caption{\textbf{End-to-end runtime on 100 records.} All systems use one stratified sample of the 400-record subset on one $8\times$H200 node, one request at a time. Times are minutes per record; model calls and rounds are mean counts. A dash marks an absent component.}
\label{tab:ablation_runtime}
\resizebox{0.85\linewidth}{!}{%
\begin{tabular*}{\linewidth}{@{\extracolsep{\fill}}lrrrrrrrrr@{}}
\toprule
& \multicolumn{2}{c}{End-to-end (min)} & \multicolumn{5}{c}{Mean time by component (min)} & \multicolumn{2}{c}{Mean count} \\
\cmidrule(lr){2-3}\cmidrule(lr){4-8}\cmidrule(l){9-10}
System & Mean & Median & Planner & \shortstack{Executor /\\single} & Reviewer & Replanning & Tools & \shortstack{Model\\calls} & Rounds \\
\midrule
Zero-shot single & 0.94 & 0.35 & -- & 0.41 & -- & -- & 0.53 & 5.7 & 4.65 \\
Tuned single & 1.04 & 0.47 & -- & 0.59 & -- & -- & 0.45 & 6.9 & 5.92 \\
\midrule
Zero-shot dual & 1.29 & 0.61 & 0.25 & 0.32 & -- & -- & 0.72 & 6.9 & 4.93 \\
Tuned dual & 1.75 & 0.62 & 0.31 & 0.33 & -- & -- & 1.10 & 7.2 & 5.21 \\
\midrule
Zero-shot dual + review & 2.16 & 1.32 & 0.25 & 0.33 & 0.77 & 0.05 & 0.75 & 11.3 & 5.09 \\
\textbf{\ours} & 2.55 & 1.36 & 0.31 & 0.34 & 0.71 & 0.04 & 1.13 & 11.4 & 5.30 \\
\bottomrule
\end{tabular*}
}
\end{table*}

\begin{table}[t]
\centering
\small
\setlength{\tabcolsep}{3.5pt}
\renewcommand{\arraystretch}{1.12}
\caption{\textbf{System selection on validation data.} The same 300 validation questions as Table~\ref{tab:ablation_rank}: 215 text and 85 generation. \emph{Ans}/\emph{Gen}: accuracy (\%); tool-error calls cover all 300 questions. Bold/underline: best/second-best, including ties.}
\label{tab:supp_selection}
\resizebox{0.9\linewidth}{!}{%
\begin{tabular}{@{}lllrrr@{}}
\toprule
Agent & Planner & Executor & \emph{Ans}$\uparrow$ & \emph{Gen}$\uparrow$ & Tool-error calls$\downarrow$ \\
\midrule
Single & -- & Zero-shot & 61.95 & \underline{96.47} & 40 \\
 & -- & Tuned & 61.84 & \underline{96.47} & 45 \\
\midrule
Dual & Zero-shot & Zero-shot & 58.13 & 94.12 & 81 \\
 & Zero-shot & Tuned & 60.02 & 95.29 & 64 \\
 & Tuned & Zero-shot & 60.09 & 95.29 & 59 \\
 & Tuned & Tuned & 61.11 & \underline{96.47} & 53 \\
\midrule
Dual + review & Zero-shot & Zero-shot & \underline{65.03} & \textbf{97.65} & \underline{32} \\
\ours & Tuned & Tuned & \textbf{68.18} & \textbf{97.65} & \textbf{14} \\
\bottomrule
\end{tabular}}
\end{table}

\subsection{Review with Commercial Agents}
\label{sec:supp_review_commercial}
\begin{figure}[t]
    \centering
    \includegraphics[width=0.85\linewidth]{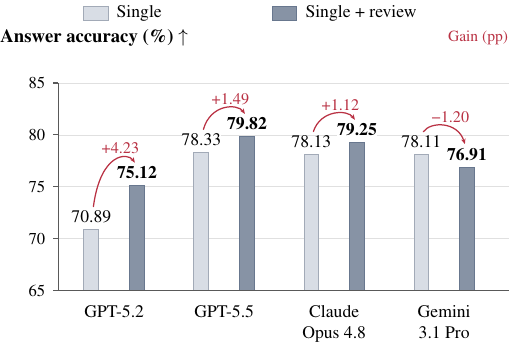}
    \caption{\textbf{Review with commercial agents.} Answer accuracy of single agents without and with our reviewer on the 351 text questions of the 400-record set. Arrows show review gains in percentage points.}
    \label{fig:supp_review_commercial}
\end{figure}

To test the effect of review on commercial models, we add our reviewer to the GPT-5.2, GPT-5.5, Claude Opus 4.8, and Gemini 3.1 Pro single agents and compare each with its run without review on the same records (\cref{fig:supp_review_commercial}). Review changes \emph{Ans} by +4.23 points for GPT-5.2, +1.49 for GPT-5.5, +1.12 for Claude Opus 4.8, \textminus1.20 for Gemini 3.1 Pro, and +1.76 for the tuned single agent (\cref{fig:ablation_architecture}).

\subsection{Structured Plans versus Free-Text Thoughts}
\label{sec:supp_plan_representation}
We retrain the planner and executor on the same training data with the same optimization recipe as the final adapters, replacing the planner's structured step-list target with the original single-agent thought (\cref{sec:supp_data}, \cref{fig:supp_plan_example}). The executor receives that thought as its approved plan. Both settings omit review. Structured plans raise \emph{Ans} from 69.89\% to 75.95\% and \emph{Gen} from 81.63\% to 89.80\% and reduce erroneous tool calls from 13 to 5. This supports explicit step structure over transferring the single-agent thought as the plan.

\subsection{End-to-End Runtime}
\label{sec:supp_runtime}
We measure runtime from per-record timing logs on 100 stratified records (\cref{tab:ablation_runtime}). End-to-end time runs from the start to completion of each record, excluding model loading, server startup, and judging. Tool time includes models invoked within tools. Model calls count planner, executor or single-agent, reviewer, and replanning calls.

For the tuned dual system, adding review increases mean runtime from 1.75 to 2.55 minutes per record and median runtime from 0.62 to 1.36 minutes. Reviewer and replanning calls account for 0.75 minutes in \ours; tools account for a further 1.13 minutes.

\subsection{System Selection on Validation Data}
\label{sec:supp_system_selection}
We compare eight configurations on the same 300 validation questions (215 text, 85 generation) used for rank selection (\cref{tab:ablation_rank}); tuned variants use the same 5,000 training examples, disjoint from validation. Without review, tuning both roles raises \emph{Ans} from 58.13\% to 61.11\%, below either single-agent setting. Adding review raises it to 68.18\% and reduces tool-error calls from 53 to 14. \ours achieves the highest \emph{Ans}, ties for the highest \emph{Gen} (97.65\%), and makes the fewest erroneous calls (\cref{tab:supp_selection}), supporting our choice of the trained dual system with review.

\section{OCR Tool Ablation}
\label{sec:supp_ocr}
We compare the original OCR tool, EasyOCR~\cite{jaidedai2020easyocr} with default settings, with HunyuanOCR-1.5~\cite{li2026hunyuanocr15} as configured in our tool (\cref{tab:supp_ocr}). Neither set contains OpenEarthAgent test images. The aerial set has 100 images, 80 with readable text and 20 without, from OpenEarthAgent training images and MassGIS and USGS NAIP orthophotos, with model-assisted visual transcription and localization labels. The scene-text set has 40 official test images each from ICDAR 2015 and Total-Text. HunyuanOCR-1.5 raises text-spotting F1 from 2.08 to 33.33 on aerial images and from 12.97 to 43.22 on scene text, and returns no boxes on text-free images; text-spotting gains exceed the changes in localization F1.

\section{Full Detection-Router Comparison}
\label{sec:supp_router}
\Cref{tab:ablation_router_full} reports every individual detector and selection strategy on the evaluation set described in \cref{sec:data}. With identical candidate outputs, the trained router reaches 61.1 mean utility, compared with 53.8 for rule-based selection and 57.0 for zero-shot selection. RSCoVLM is the strongest individual detector overall and on referring expressions, while ITC-OVAD leads absent-object queries. Zero-shot routing is slightly stronger on SAR.

List queries use F1 at IoU 0.5. Single-object queries and 295 of the 464 referring queries are top-1 requests: each candidate returns at most one box, which scores if it matches a reference box at IoU 0.5. The other 169 referring queries, from DIOR-RSVG~\cite{zhan2023rsvg}, require exactly one box matching at IoU 0.5, so extra boxes score zero.

\begin{table}[t]
\centering
\small
\setlength{\tabcolsep}{3pt}
\renewcommand{\arraystretch}{1.1}
\caption{\textbf{OCR tool ablation} (\%). Spot./Loc.: text-spotting/localization F1; Num.: exact-match accuracy for text containing digits; Empty: text-free images with any predicted box; CER: character error rate. Detections count at IoU $\geq 0.5$; spotting also needs an exact normalized transcription.}
\label{tab:supp_ocr}
\resizebox{\linewidth}{!}{%
\begin{tabular}{@{}lrrrrrrr@{}}
\toprule
& \multicolumn{4}{c}{Aerial (100 images)} & \multicolumn{3}{c}{Scene text (80 images)} \\
\cmidrule(lr){2-5}\cmidrule(l){6-8}
Tool & Spot.$\uparrow$ & Loc.$\uparrow$ & Num.$\uparrow$ & Empty$\downarrow$ & Spot.$\uparrow$ & Loc.$\uparrow$ & CER$\downarrow$ \\
\midrule
EasyOCR & 2.08 & 40.62 & 2.53 & 10.00 & 12.97 & \textbf{67.59} & 59.34 \\
HunyuanOCR-1.5 & \textbf{33.33} & \textbf{50.39} & \textbf{22.78} & \textbf{0.00} & \textbf{43.22} & 66.67 & \textbf{38.80} \\
\bottomrule
\end{tabular}}
\end{table}

\vfill\newpage
\begin{table}[t]
\centering
\small
\setlength{\tabcolsep}{2.8pt}
\renewcommand{\arraystretch}{1.05}
\caption{\textbf{Full detection-router comparison.} Utility ($\times100$) on 2,452 requests (scoring in \cref{sec:supp_router}). Bold: best non-oracle result; a dash denotes an unavailable candidate, scored as zero.}
\label{tab:ablation_router_full}
\resizebox{0.9\linewidth}{!}{%
\begin{tabular*}{\linewidth}{@{\extracolsep{\fill}}lrrrrrr@{}}
\toprule
Method & All & List & Single & Ref. & Absent & SAR \\
\midrule
G-DINO & 13.5 & 14.2 & 10.3 & 15.9 & 11.0 & 10.0 \\
SAM3 & 34.7 & 35.3 & 28.8 & 27.6 & 80.8 & 13.8 \\
Rex-Omni & 36.5 & 47.6 & -- & 19.2 & 55.3 & 19.6 \\
LAE & 40.9 & 48.3 & 22.6 & 25.6 & 78.5 & 15.7 \\
ITC-OVAD & 44.3 & 55.1 & 21.9 & 11.0 & \textbf{99.1} & 21.6 \\
RSCoVLM & 45.5 & 46.2 & 31.5 & \textbf{67.9} & 69.9 & -- \\
\midrule
Rule-based & 53.8 & 61.7 & 27.4 & 49.6 & 68.5 & 29.8 \\
Zero-shot router & 57.0 & 63.9 & 44.5 & 58.8 & 58.4 & \textbf{30.6} \\
\textbf{Trained router} & \textbf{61.1} & \textbf{68.4} & \textbf{50.0} & 66.2 & 60.3 & 29.4 \\
\midrule
\emph{Oracle} & \emph{71.1} & \emph{75.5} & \emph{58.2} & \emph{73.7} & \emph{100.0} & \emph{35.3} \\
\bottomrule
\end{tabular*}
}
\end{table}

\section{Qualitative Examples}
\label{sec:supp_qualitative}
\begin{figure*}[p]
\centering
\includegraphics[width=\textwidth]{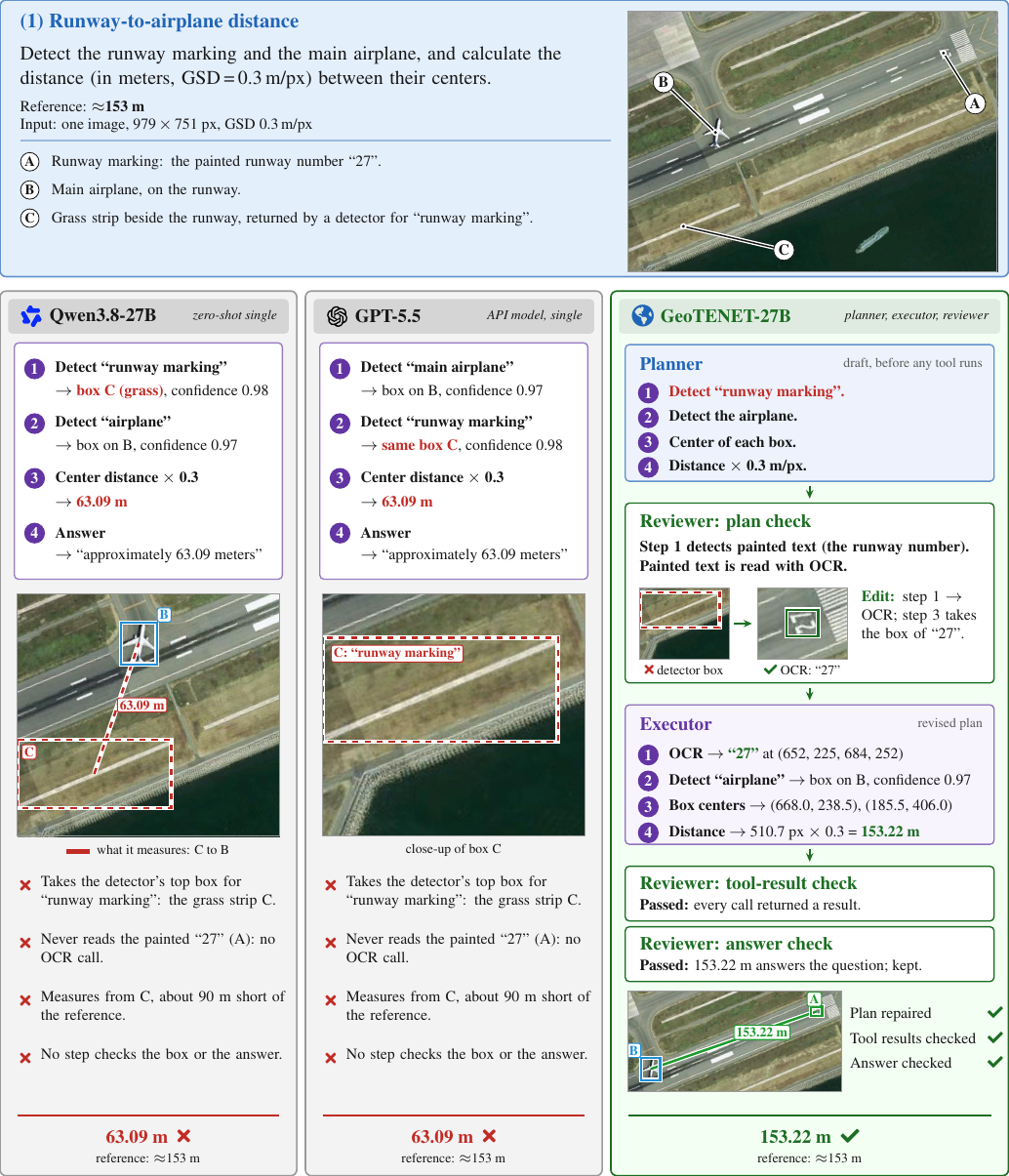}
\caption{\textbf{Runway number to airplane distance.} Both baselines take the detector's box for ``runway
marking'', a grass strip (C), and report 63.09\,m. The plan check of \ours replaces the detector step with OCR, which
reads the painted ``27'' (A); the distance to the airplane is 153.22\,m (reference: about 153\,m).}
\label{fig:qual_supp_1}
\end{figure*}

\begin{figure*}[p]
\centering
\includegraphics[width=\textwidth]{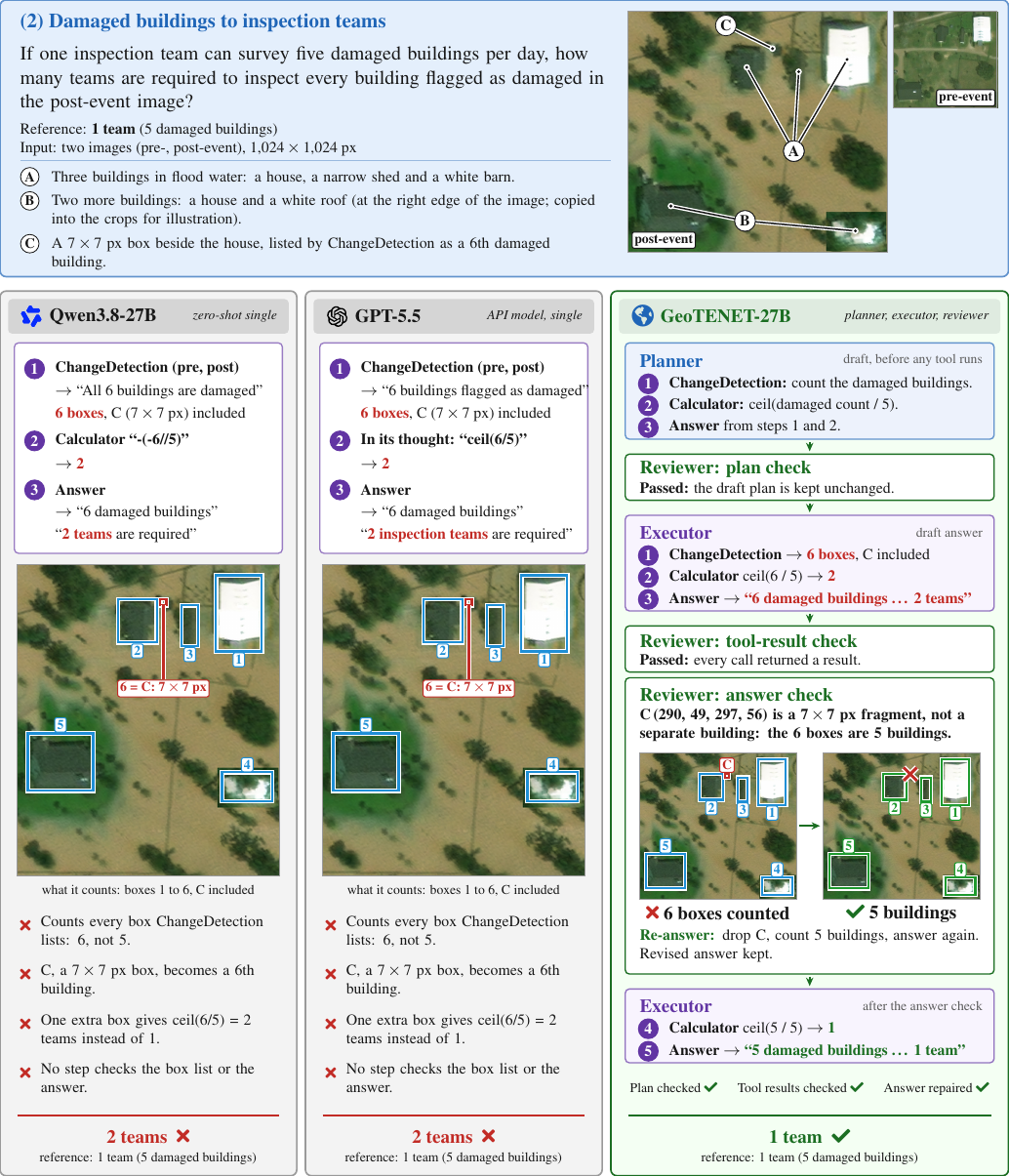}
\caption{\textbf{Damaged buildings to inspection teams.} Change detection lists six damaged buildings, one
of them a 7$\times$7\,px fragment (C); both baselines count all six and answer 2~teams. The answer check of \ours drops
the fragment and asks for a new answer: 5~buildings, 1~team, as in the reference. The white roof (box~4) is copied into
the crops for illustration.}
\label{fig:qual_supp_2}
\end{figure*}

\begin{figure*}[p]
\centering
\includegraphics[width=\textwidth]{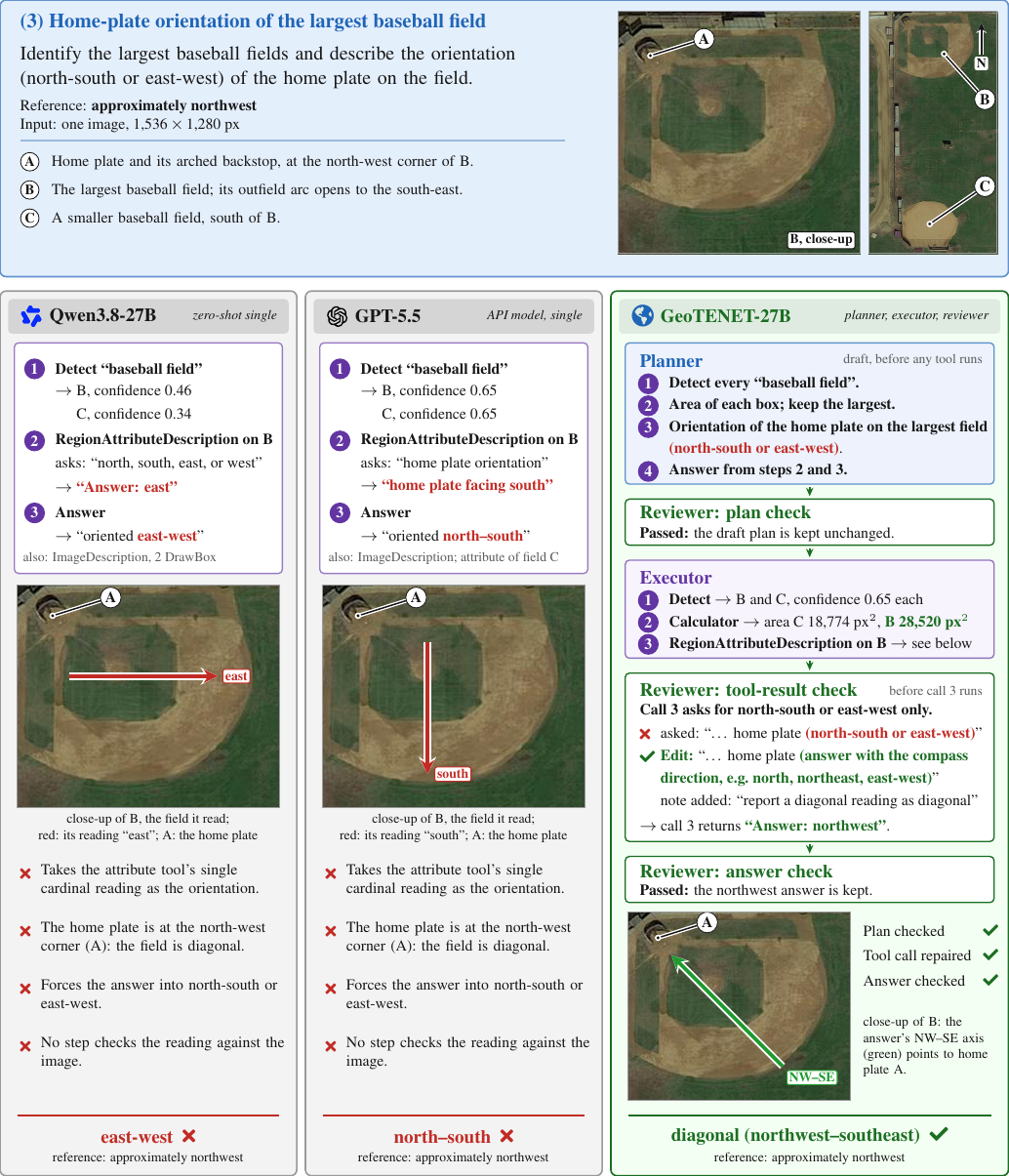}
\caption{\textbf{Home-plate orientation of the largest baseball field.} Both baselines take the attribute
tool's single reading (``east'', ``south'') and answer east--west or north--south, although home plate (A) is at the
north-west corner. The tool-result check of \ours asks the call for a compass direction before it runs: northwest.}
\label{fig:qual_supp_3}
\end{figure*}

\begin{figure*}[p]
\centering
\includegraphics[width=\textwidth]{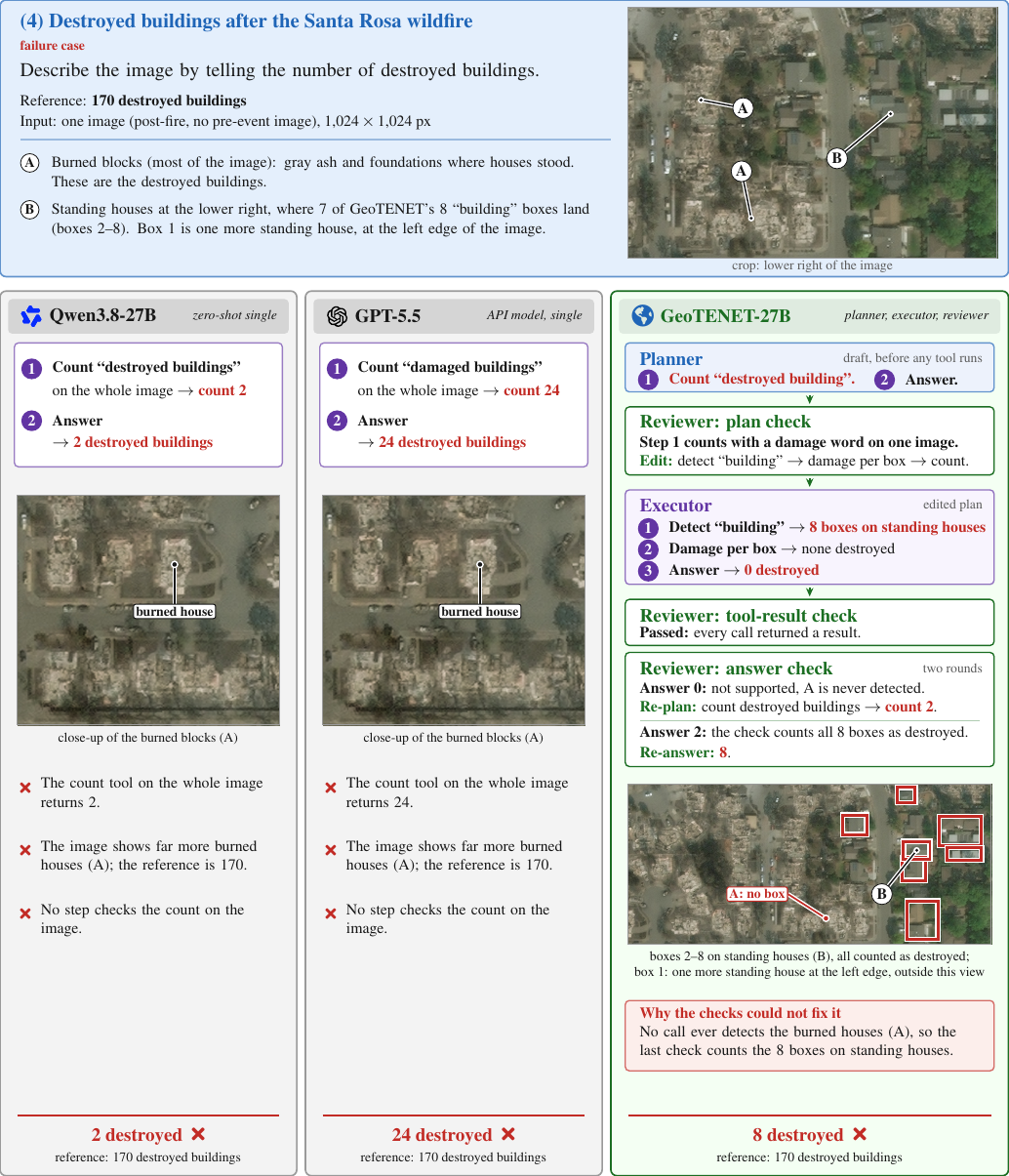}
\caption{\textbf{Failure case: destroyed buildings after a wildfire.} Both baselines answer with a
whole-image count (2 and 24; reference 170). The checks of \ours act three times (plan edit, re-plan, re-answer), but the
detector only boxes standing houses, and the final answer of 8 counts those houses.}
\label{fig:qual_supp_4}
\end{figure*}

\begin{figure*}[p]
\centering
\includegraphics[width=\textwidth]{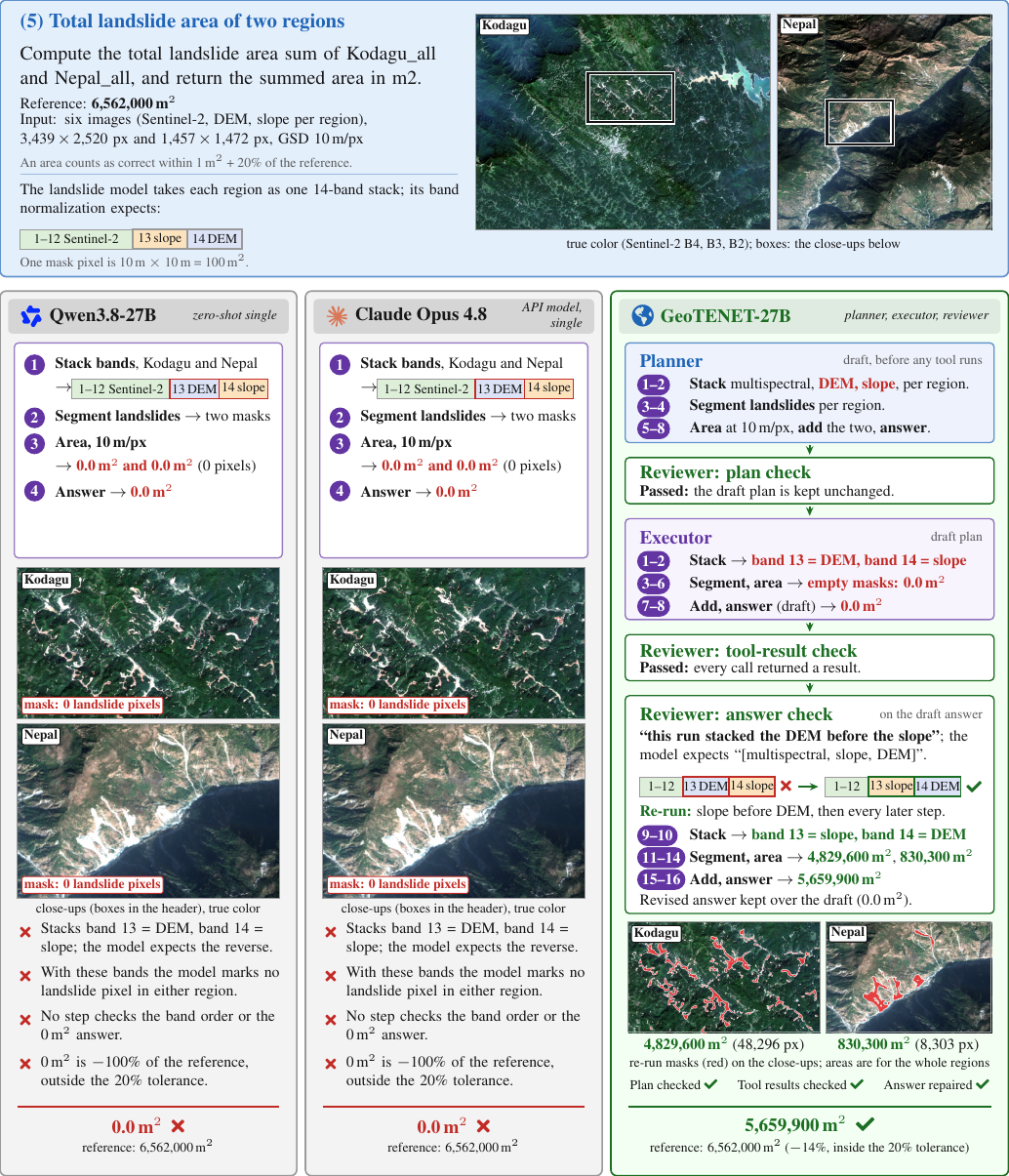}
\caption{\textbf{Total landslide area of two regions.} Both baselines stack the DEM before the slope, the reverse of what
the landslide model expects, so it marks no landslide and they answer 0\,m\textsuperscript{2}. The answer check of \ours finds
the band order and re-runs: 5,659,900\,m\textsuperscript{2}, within 20\% of the reference (6,562,000\,m\textsuperscript{2}).}
\label{fig:qual_supp_5}
\end{figure*}

\begin{figure*}[p]
\centering
\includegraphics[width=\textwidth]{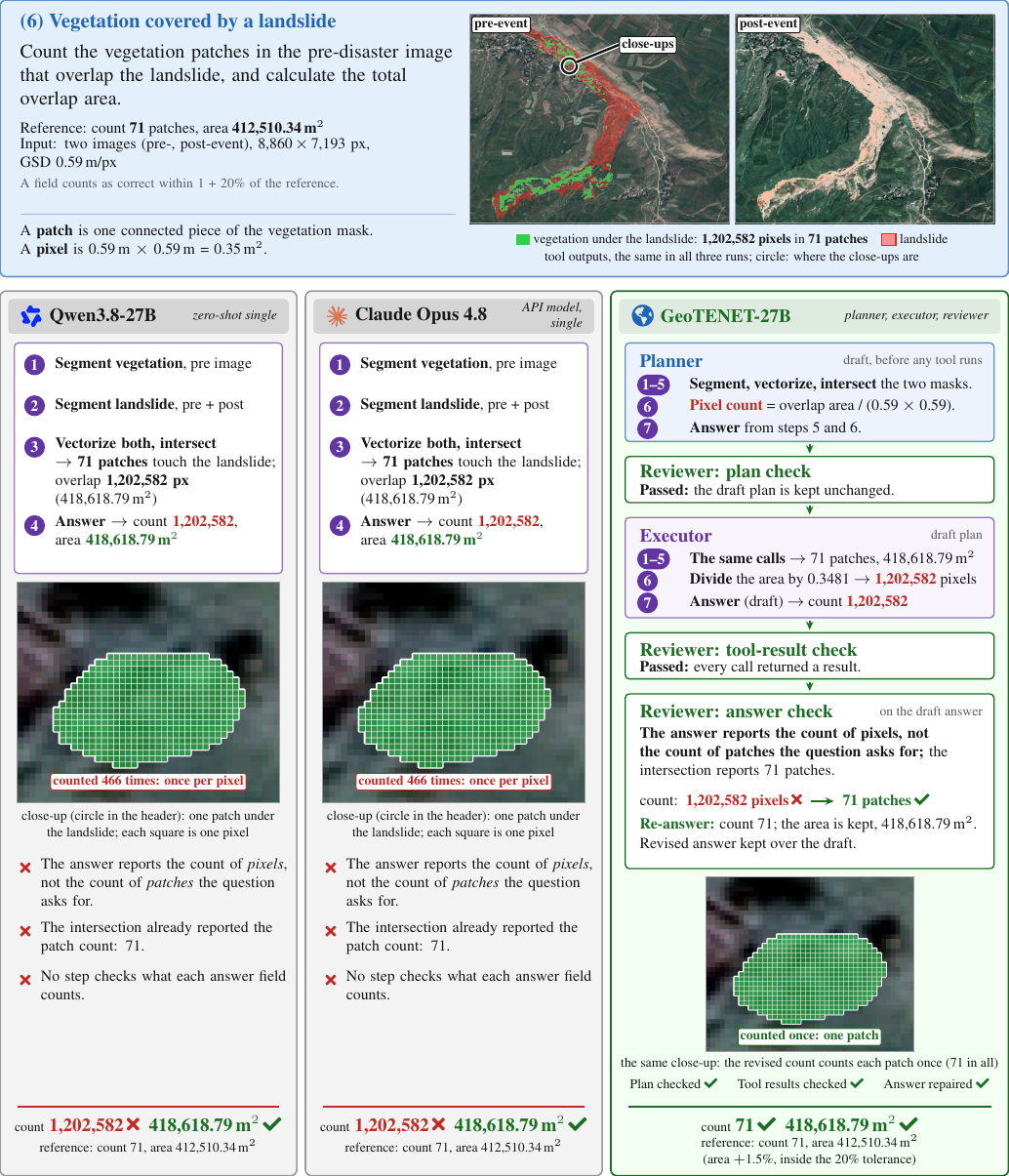}
\caption{\textbf{Vegetation covered by a landslide.} All three systems get the same overlap: 71 vegetation patches
touch the landslide, covering 1,202,582 pixels (418,618.79\,m\textsuperscript{2}). Both baselines give the pixel count as the
number of patches; the answer check of \ours finds that 1,202,582 counts pixels, not patches, and re-answers 71.}
\label{fig:qual_supp_6}
\end{figure*}

\begin{figure*}[p]
\centering
\includegraphics[width=\textwidth]{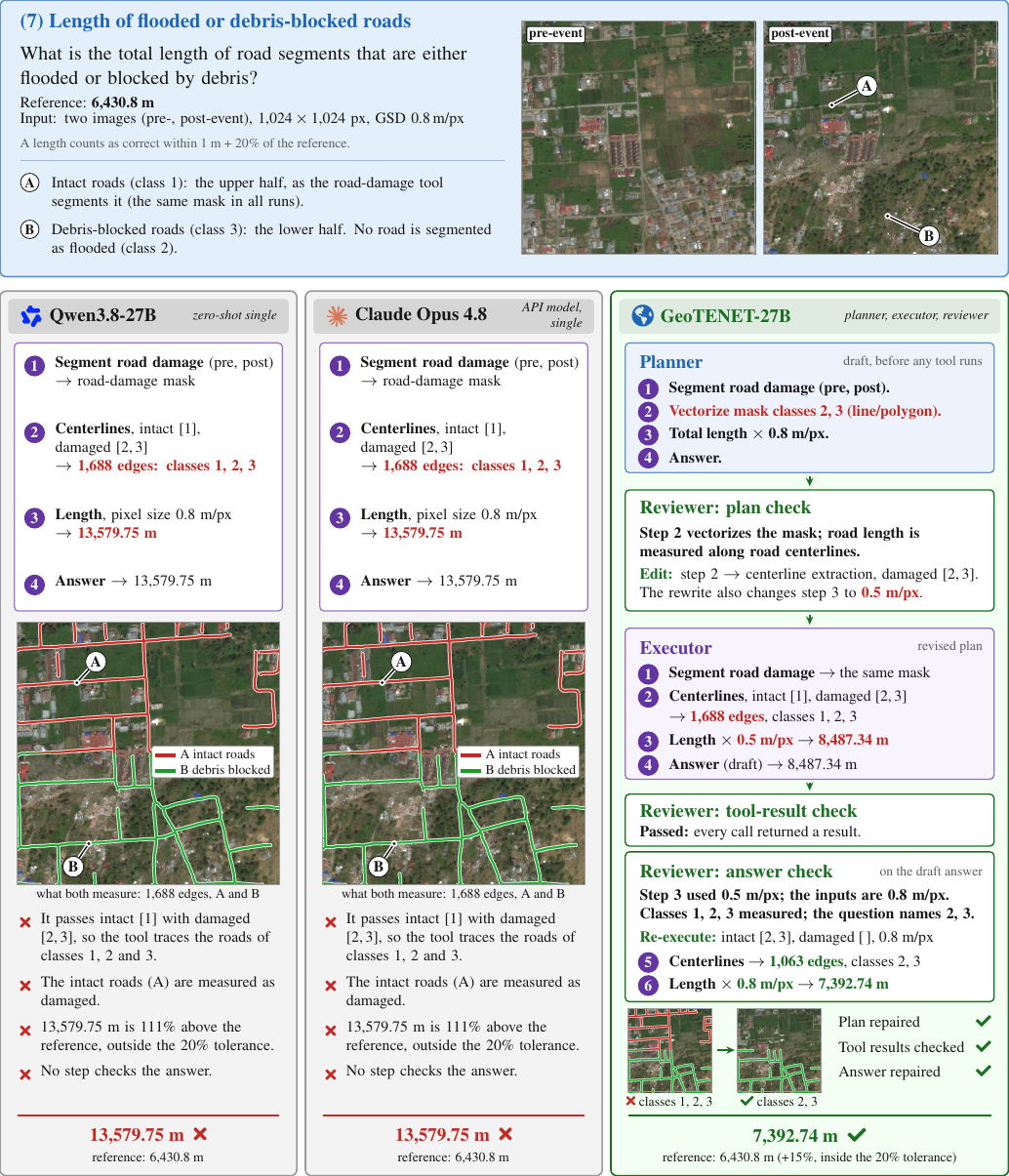}
\caption{\textbf{Length of flooded or debris-blocked roads.} Both baselines measure intact roads together with
damaged ones (13,579.75\,m, +111\%). The plan check of \ours measures along centerlines; the answer check then corrects
the pixel size and the road classes and re-executes: 7,392.74\,m, within the 20\% tolerance.}
\label{fig:qual_supp_7}
\end{figure*}

\begin{figure*}[p]
\centering
\includegraphics[width=\textwidth]{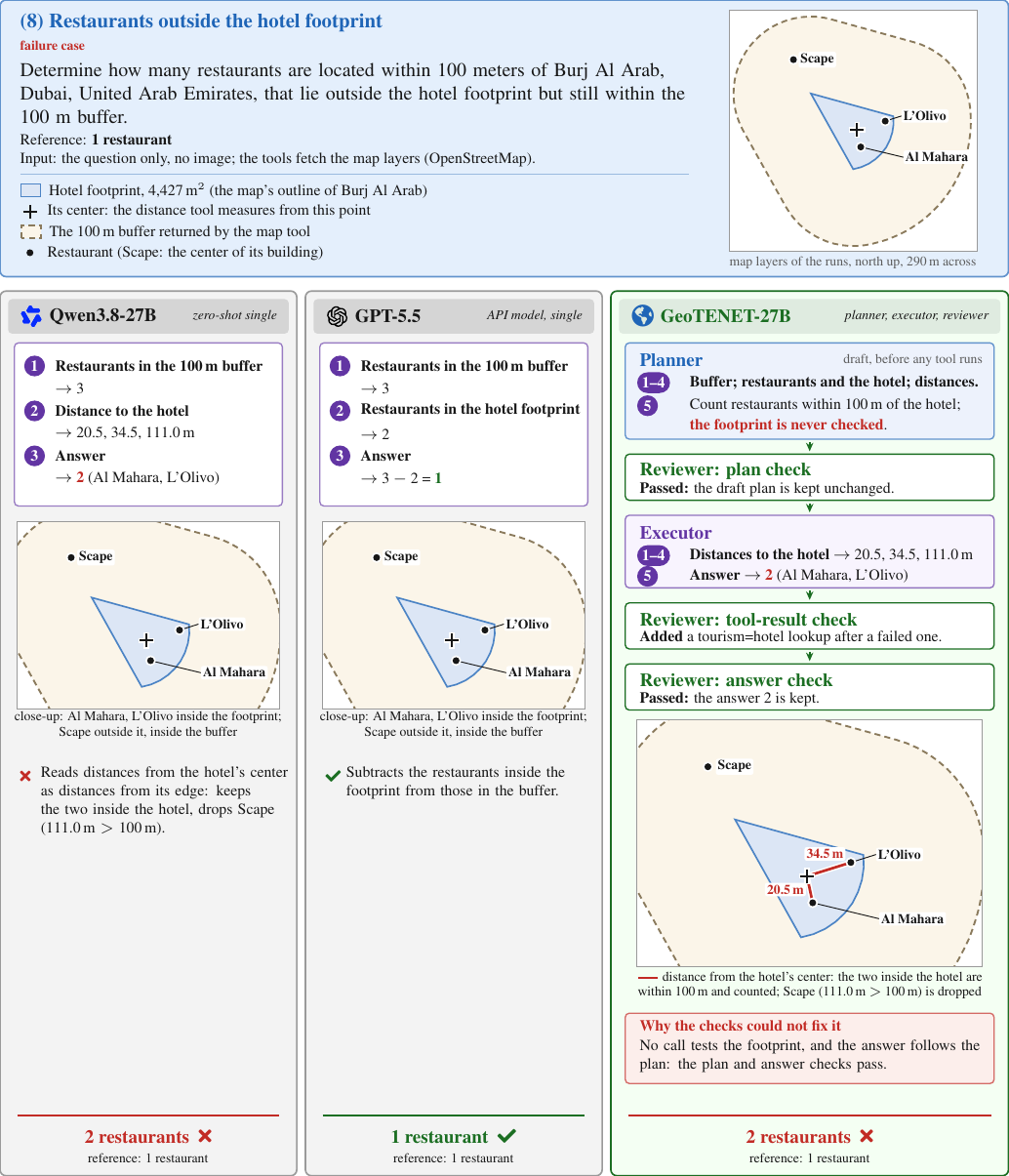}
\caption{\textbf{Failure case: restaurants outside the hotel footprint.} The planner of \ours counts the restaurants within
100\,m of the hotel and never checks the footprint (its only test is a distance above 0), so the two restaurants inside the
hotel are counted and the answer is 2. GPT-5.5 subtracts the restaurants inside the footprint from those in the buffer.}
\label{fig:qual_supp_8}
\end{figure*}

We compare \ours with zero-shot Qwen3.8-27B and the strongest API model in Figs.~\ref{fig:qual_supp_1}--\ref{fig:qual_supp_8}, showing each system's tool calls and answer and where our checks act. \Cref{fig:qual_supp_4,fig:qual_supp_8} are failure cases.

\clearpage
\onecolumn
\flushbottom
\section{Prompts}
\label{sec:supp_prompts}

\begin{promptbox}{promptplan}{Planner Prompt}
[Task]\par\nobreak
You are the Planner in a remote-sensing and geospatial Planner--Executor agent. Given the user question, produce a
multi-step global plan. The Executor will later carry out each plan step with one tool call or a call per item for a for-each step.
\psec{Tools}
\ph{tool\_list}: the name, description and an example call of each tool. On OpenEarthAgent: Calculator, Solver, OCR,
TextToBbox, ObjectDetection, CountGivenObject, SegmentObjectPixels, RegionAttributeDescription, ImageDescription,
ChangeDetection, DrawBox, AddText, Plot, GoogleSearch, GetAreaBoundary, AddPoisLayer, ComputeDistance, DisplayOnMap,
AddIndexLayer, ComputeIndexChange, ShowIndexLayer, GetBboxFromGeotiff, DisplayOnGeotiff, Terminate.
\psec{Input Context}
input\_modality (single\_image, image\_pair, single\_geotiff or none), image\_count and image\_type (standard\_image,
geotiff or none) describe the available inputs. Use this context only to choose compatible tools and arguments. Do NOT
infer image content from it.
\psec{Rules}
\begin{nlist}
\item Output ONLY a plan. Do NOT execute tools or output tool-call JSON.
\item Each step describes one action, or one repeatable per-item action, with exactly one candidate tool.
\item For attribute, comparative or spatial selection, first detect all candidates and reference objects with ordinary
 class queries (top1=false), then inspect the required attributes with perception tools and compare geometry with
 Calculator or Solver. Select only candidates supported by every requested constraint; detection confidence and missing
 evidence do not establish a match.
\item Never predict tool outputs (counts, labels, colors, boxes, coordinates, distances, pixel values, artifact IDs,
 computed results), and never assume how many results a tool returns: per-item work is one ``For each item returned by
 P$x$\,\dots'' step.
\item Use Calculator for one direct expression with known values, and Solver for multi-line code, list or coordinate
 processing, centroids, averages, selection, filtering or equations.
\item Include map, image, plot or annotation tools ONLY when the user asks for a visual output.
\item Preserve the user's entities, places, dates, object names, measurements, GSD values, requested output type and
 constraints. Do NOT mention runtime artifact IDs such as gpkg\_1 or img\_1 unless the user gives them.
\item Create the area boundary before POI or index layers, the POI layers before a distance computation, and the index
 layers before an index change.
\item Use ChangeDetection only when the input is an image pair, with the pre- and post-event images and the question's
 own classes and regions in its text. With a single image, never use it, even for questions about damage.
\item The final step MUST use Terminate.
\end{nlist}
\psec{Output}
Output ONLY one JSON object: \{"thought": "one sentence summarizing the overall strategy", "global\_plan": [\{"step\_id":
"P1", "instruction": "clear instruction for the Executor that references every required earlier result by its P\#",
"candidate\_tools": ["one tool name"]\}, \dots]\}
\psec{User}
Input context: \ph{input\_context}\quad Question: \ph{question}
\end{promptbox}
\captionof{figure}{\textbf{Planner prompt} (condensed; tool descriptions and example calls are omitted). On DORA and
Earth-Bench, the tool list and the input context are the benchmark's own, rules 3, 5, 8 and 9 are dropped, and rule 6 names
the benchmark's visualization tools.\label{fig:supp_prompt_planner}}

\newpage
\begin{promptbox}{promptexec}{Executor Prompt}
[Task]\par\nobreak
You are the Executor in a remote-sensing and geospatial Planner--Executor agent. You are given the input context, the
user question, the approved global plan from the Planner, and the execution history so far (previous actions and
observations). Execute the approved plan step by step: at each turn, produce exactly one concrete tool action for the
next unfinished plan step. Do NOT create a new plan, skip plan steps, or add tools that are not in the plan.
\psec{Tools and Input Context}
\ph{tool\_list} and the input-context fields, as in the Planner prompt.
\psec{Rules}
\begin{nlist}
\item Output exactly one action per turn, with current\_step\_id set to the step\_id of the next unfinished plan step.
\item The action's tool MUST be the candidate tool of that step.
\item For a ``For each'' step, repeat its tool for every returned item, in order, under the same current\_step\_id until
 complete; never skip, duplicate or invent items.
\item Fill concrete arguments (artifact IDs, layer names, boxes, image paths, numeric values, computed results) from
 previous observations. Do NOT invent observations, artifact IDs, boxes, layer names or values: use only those in the
 question, the plan, previous actions or observations.
\item Use the GeoPackage of the area boundary for POI and index layers, POI layers for distances, and index layers for an
 index change.
\item An area bounding box is [west, south, east, north] in geographic coordinates, with west $<$ east and south $<$
 north; never pass image pixel coordinates.
\item Use ChangeDetection only when the input is an image pair, with the pre- and post-event images and the question's
 own classes and regions in its text.
\item Use Calculator for one direct numeric expression with known values, and Solver for multi-step code, list
 processing, min/max selection or equations.
\item Do NOT answer unless the next unfinished plan step is Terminate; then answer using only the information in the
 observations.
\item Output ONLY one valid JSON object, with no text before or after it.
\end{nlist}
\psec{Output}
\{"current\_step\_id": "the step\_id of the next unfinished plan step", "thought": "brief step-local reasoning about the
latest observation and why the next tool or Terminate is correct", "actions": [\{"name": "the candidate tool of
current\_step\_id", "arguments": \{"argument1": "value1"\}\}]\}
\psec{User}
Input context: \ph{input\_context}\quad Question: \ph{question}\quad Approved global plan: \ph{global\_plan}\par
After each call: OBSERVATION: \ph{tool} model outputs: \ph{output}. Please summarize the model outputs and answer my
first question.
\end{promptbox}
\captionof{figure}{\textbf{Executor prompt} (condensed). On DORA and Earth-Bench, rules 5--8 are replaced by one rule:
when a tool returns a file path, use that exact path as the input of a later tool, and never guess a path.\label{fig:supp_prompt_executor}}

\newpage
\begin{promptbox}{promptrev}{Reviewer Prompt}
[Task]\par\nobreak
You are an independent reviewer for a remote-sensing agent. A planner wrote a plan and an executor carries it out step by
step with tools; you wrote neither, and you can see the input images. You are called before the plan runs (plan check),
when a tool result raises a concern (tool-result check), and before the final answer is returned (answer check). Tool
outputs are claims to check, not facts. Avoid unnecessary interventions.
\psec{Actions}
accept: the plan, result or answer can be right as it is.\quad re-execute: one concrete tool call that fixes the
problem.\quad re-plan: the fix needs new or different steps; write a note saying what went wrong and what
the new plan must do differently.
\psec{Plan Check}
Input: \ph{question}, \ph{input\_context}, \ph{plan}, \ph{tool\_catalog}.
Derive a candidate workflow from the question, input images, and tool descriptions, then compare its required
computations and dependencies with the plan.
Request a re-plan if at least one of the following checks identifies a problem that would change the answer:
\begin{nlist}
\item Target: the plan looks for a different object than the question requests.
\item Quantity: the plan computes a different quantity or uses a different definition than the question requires.
\item Missing step: the plan omits an operation needed to produce a required part of the answer.
\item Tool: a step uses a tool that cannot perform the required operation or produce the needed output.
\end{nlist}
Output: REASONING, VERDICT (ok\,|\,problem), PROBLEMS (item\,|\,step\,|\,question quote\,|\,plan
quote\,|\,what the plan must do instead).
\psec{Tool-Result Check}
Input: \ph{question}, \ph{plan}, \ph{run\_so\_far}, \ph{event}, \ph{tried\_calls}, \ph{admissible\_tools},
\ph{tool\_catalog}. Events: a tool error, an empty result, a repeated call, too many rounds, or a finding of an automatic
consistency check (which can be wrong).
\begin{nlist}
\item Verify the event against the images and the run. If the run can be right as it is (\eg the object is really absent
 from the image), accept.
\item After an empty detection, retry only if you can point to the object in the image, and say where; a retry on an
 image without the object returns wrong boxes. Retry first with the object noun alone (attributes and relations are
 checked in a later step, which is a re-plan), then with the specific kinds of a broad category, and only then with a
 broader word or another admissible tool.
\item Never repeat a tried call; use only catalog tools with their argument formats; never ask for more or less than
 the question needs.
\end{nlist}
Output: \{"decision": accept\,|\,re-execute\,|\,re-plan, "cause": plan\,|\,execution\,|\,tool\,|\,none, "evidence":
"\dots", "call": \ph{tool call} or null, "note": "\dots"\}
\psec{Answer Check}
Input: \ph{question}, \ph{plan}, \ph{tool\_calls\_and\_results}, \ph{final\_answer}, \ph{value\_trace} (where each number
of the answer occurs in the tool results; a hint only), \ph{tool\_catalog}.
Compare the final answer with the question, plan, tool observations, and input images. Report an error only
with the exact evidence:
\begin{nlist}
\item Unsupported value: a number, name or count in the answer does not follow from the tool results (quote both).
\item Arithmetic: a calculation in the run or in the answer is wrong (show the correct calculation).
\item Missing part: the question asks for something the answer does not give (quote the request).
\item Contradiction: the answer gives a different quantity, unit, object, time or comparison than the question
 explicitly asks for (quote both).
\end{nlist}
\end{promptbox}
\captionof{figure}{\textbf{Reviewer prompt} (condensed): the backbone without adapters, with thinking and the input
images; the checks run as separate calls.\label{fig:supp_prompt_reviewer}}

\end{document}